\documentclass{article}
\usepackage{rope_arxiv}
\usepackage{flafter} 
\usepackage{placeins} 
\usepackage{hyperref}
\title{One Learning Rate, Many Positional Steps: Position-Aware RoPE Preconditioning}

\author{%
  Hanzhen Zhao$^{1}$,\;
  Zhisheng Tao$^{2}$,\;
  Zhaochen Yu$^{1}$,\;
  Liqun Cao$^{2}$,\\[0.4em]
  \bfseries Ah-Hwee Tan$^{3}$,\;
  Anji Liu$^{1}$,\;
  Shuicheng Yan$^{1}$,\;
  Pan Zhou$^{3}$\\[0.6em]
  \normalsize $^{1}$National University of Singapore\\[0.2em]
  \normalsize $^{2}$Chinese Academy of Sciences\\[0.2em]
  \normalsize $^{3}$Singapore Management University\\[0.5em]
  {\normalfont\normalsize
    \href{https://github.com/thos314/pa-optimizers}
         {\textcolor{blue}{Code repository}}%
  }
}

\usepackage{tabularx,colortbl}
\definecolor{papertableblue}{RGB}{230,243,255}
\newcommand{\paperTableSetup}[1][5pt]{%
  \small
  \setlength{\tabcolsep}{#1}%
  \renewcommand{\arraystretch}{1.15}%
  \setlength{\heavyrulewidth}{1pt}%
  \setlength{\lightrulewidth}{0.4pt}%
  \setlength{\cmidrulewidth}{0.4pt}%
}
\newcommand{\paperHead}[1]{{\bfseries\boldmath #1}}
\newcommand{\paperTableNotes}[1]{%
  \par\smallskip
  \begin{minipage}{\linewidth}\footnotesize\raggedright #1\end{minipage}%
}

\begin{document}

	\maketitle

	\begin{abstract}
Rotary positional embeddings (RoPE) assign different frequencies to
two-dimensional query/key pairs, yet standard optimizers ignore this structure.
We identify a potential \emph{RoPE-induced learning-rate mismatch}: the same
parameter-space turn can induce different positional steps across pairs, with
sensitive pairs potentially limiting the stable global learning rate. We derive
an analytic sensitivity for each pair and show that the same frequency-dependent
structure appears in a RoPE-specific component of the local generalized
Gauss--Newton geometry. Based on this, we propose
\emph{Position-Aware Preconditioning} (PA), which preserves the scale-changing
part of a base-optimizer update and recalibrates only its turning part using
RoPE information. PA requires no extra forward/backward pass or per-parameter
optimizer state and retains first-order convergence guarantees for its gradient
specialization. On C4 pretraining with 130M- and 350M-parameter LLaMA-style
models, PA improves AdamW and Muon, reaching baseline training-loss levels
with 13--27\% \mbox{fewer optimizer updates.} 
	\end{abstract}

	\section{Introduction}
	\label{sec:introduction}
	Transformer attention decides which tokens should interact by comparing their
	query and key representations~\citep{vaswani2017attention}. Rotary positional
	embeddings (RoPE) add relative position to this comparison by grouping query
	and key coordinates into two-dimensional pairs and rotating each pair according
	to token position~\citep{su2021roformer}. A simple way to picture each RoPE pair
	is as a clock hand: its length controls how strongly that pair contributes, its
	direction determines its current orientation, and its RoPE frequency determines
	how quickly the hand rotates as the distance between two tokens changes.
	Although the RoPE rotations themselves are fixed, the query and key projections
	that produce these clock hands are learned. Training therefore changes not only
	the content represented by the model, but also the vectors through which RoPE
	expresses relative position.

	This creates a natural optimization problem. An optimizer changes model
	parameters, but what ultimately matters is how much those changes alter model
	behavior. AdamW~\citep{loshchilov2019decoupled} and
	Muon~\citep{liu2025muon}, for example, adapt updates using gradient statistics
	or matrix structure, but do not use the RoPE frequency attached to each
	query/key pair. An update to a RoPE pair can either change the hand's length or
	turn it: the former mainly changes feature strength, whereas the latter changes
	how the pair participates in relative-position computation. Since different
	pairs rotate at different frequencies, the same turn need not produce the same
	positional effect. A common parameter-space update rule can therefore yield
	very different positional step sizes across RoPE pairs, creating a hidden
	imbalance in how aggressively they are updated.

	Frequency differences alone, however, are not enough to justify modifying the
	optimizer. We first need to establish that comparable turns indeed produce
	substantially different positional effects across RoPE pairs, and to quantify
	how large this mismatch can be. Even then, such a geometric difference matters
	for optimization only if it also appears in the actual training objective and
	affects the step sizes that training can safely take. Only after these two
	connections are established does it become meaningful to ask how the mismatch
	should be corrected. Ideally, the correction should use the RoPE information
	already known from the architecture, while preserving the update learned by a
	strong base optimizer and adding little training overhead. This would turn
	RoPE's fixed frequency structure from a representation mechanism into useful
	optimization guidance.

	\noindent\textbf{Contributions.} We address these challenges in three steps: we first
	quantify the turn sensitivity of each RoPE pair, then connect this
	frequency-dependent structure to the local geometry of the training objective,
	and finally introduce Position-Aware Preconditioning (PA), a lightweight
	wrapper that preserves the base optimizer's local scale component while
	recalibrating its turn.

First, we identify a \emph{RoPE-induced learning-rate mismatch}: the same
parameter-space step can produce very different positional steps across RoPE
pairs, making sensitive pairs potential training bottlenecks. For pair $i$
with frequency $\theta_i$, define
$S_i=\mathbb E_{h\sim\pi}
\left[4\sin^2\left(\frac{h\theta_i}{2}\right)\right]$,
where $h$ is relative token distance and $\pi$ its distribution. A scale change
leaves the scale-normalized positional behavior unchanged, whereas a small turn
$\phi$ yields a squared positional-response change $\mathcal O(S_i\phi^2)$. Thus,
$S_i$ measures how strongly the same turn moves pair $i$ in positional behavior,
with more sensitive pairs potentially constraining a shared learning rate.

Second, we show that the sensitivity $S_i$ also enters the actual training objective, so the
mismatch is not an artifact of our positional measure. For pair $i$, the
RoPE-modulated attention interaction contains the rotation
$R(h\theta_i)$. We isolate the RoPE-specific part of its Jacobian and show
that it carries the factor $2\sin(h\theta_i/2)$; averaging its squared effect
over relative distances therefore recovers the same sensitivity $S_i$. Propagating this response via a generalized Gauss--Newton
geometry~\citep{martens2020natural} yields an
$S_i$-dependent local loss-curvature component. So the
architecture-known RoPE sensitivity directly informs the real optimization
geometry, providing a principled signal for \mbox{calibrating frequency-dependent updates.}

Third, we propose \emph{Position-Aware Preconditioning} (PA) to correct this
RoPE-induced step-size imbalance while preserving the base optimizer's update. For pair
$i$, PA keeps the scale component unchanged and rescales only the turn by
$p_i=(1+\kappa S_i)^{-1},$
where $\kappa\geq0$ controls the correction strength. This changes the
effective positional learning-rate coefficient from $S_i$ to $S_i/(1+\kappa S_i)$, suppressing
overly sensitive pairs and reducing their step-size bottleneck.
PA is a
lightweight wrapper for optimizers such as AdamW and Muon: it requires no
extra forward/backward pass or persistent curvature state and retains
first-order convergence guarantees for its gradient specialization.

Finally, we evaluate whether this architecture-aware correction translates into
a meaningful training benefit. On C4 pretraining~\citep{raffel2020t5} with
130M- and 350M-parameter LLaMA-style models~\citep{touvron2023llama}, PA
improves both AdamW and Muon across the four reported model-optimizer
settings, reaching the corresponding baseline training-loss levels with
approximately 13--27\% fewer optimizer updates, with modest per-step
overhead and no measurable increase in peak allocated GPU memory.

\subsection{Related Work}

	\noindent\textbf{Optimization for large-scale language models.}
	Adam~\citep{kingma2015adam} and AdamW
	adapt
	updates using coordinate-wise gradient statistics and remain widely used for
	Transformer pretraining and fine-tuning~\citep{zhao2407deconstructing}.
	Recent methods exploit richer parameter structure: Shampoo and related
	approaches use matrix-based statistics for preconditioning
	\citep{gupta2018shampoo,frans2025really,liu2025cosmos}, 
	SOAP combines matrix preconditioning with Adam-style adaptation
	\citep{vyas2024soap}, and Muon applies Newton--Schulz orthogonalization to
	matrix-structured gradients.
	Other examples
	include SWAN~\citep{ma2024swan}, MARS~\citep{yuan2024mars}, MARS-M~\citep{liu2025mars}, and
	Sophia~\citep{liu2024sophia}. These mainly exploit statistical or
	algebraic parameter structure; our work instead uses functional structure
	specified directly by model architecture.

	\noindent\textbf{Rotary positional embeddings.}
	RoPE was introduced in RoFormer as a positional encoding mechanism that applies
	position-dependent rotations to query and key representations, making their
	interaction depend on relative position~\citep{su2021roformer}. It has since
	become standard in decoder-only model families such as LLaMA and
	Qwen~\citep{touvron2023llama,qwen2024qwen25}. Prior work has mainly studied
	context extension and positional behavior, including Position Interpolation,
	YaRN, LongRoPE, and analyses of how attention uses different frequency bands
	\citep{chen2023extending,peng2023yarn,ding2024longrope,barbero2024round}. Differently, we keep RoPE fixed and study how its known frequency structure shapes
	the optimization geometry of the trainable queries and keys.

	\section{RoPE-Induced Positional Step Imbalance}
	\label{sec:motivation}
	\label{sec:positional_sensitivity}

	We study how updates to learned query/key parameters change positional
	behavior under fixed RoPE rotations. We identify the parameters of each
	rotary pair, separate scale from turn, and quantify the positional change
	caused by a turn. A local quadratic example explains how this response
	can constrain a shared learning rate.

		\noindent\textbf{Model setup and parameter cells.}
	Consider one attention head with even dimension $d_h$ and let
	$N=d_h/2$.
	For token representations
	$\mathbf x_m,\mathbf x_n\in\mathbb R^{d_{\mathrm{model}}}$, their
	query and key are
	$\mathbf q_m=\mathbf W_Q^{\top}\mathbf x_m$ and
	$\mathbf k_n=\mathbf W_K^{\top}\mathbf x_n$, where
	$\mathbf W_Q,\mathbf W_K\in
	\mathbb R^{d_{\mathrm{model}}\times d_h}$.
	RoPE applies block-diagonal rotations
	$\widetilde{\mathbf q}_m=\mathbf R_m\mathbf q_m$ and
	$\widetilde{\mathbf k}_n=\mathbf R_n\mathbf k_n$, with
	$\mathbf R_m=
	\operatorname{blkdiag}
	(\mathbf R(m\theta_1),\ldots,\mathbf R(m\theta_N))\in \mathbb{R}^{d_h\times d_h}$
	and
	\[
	\mathbf R(\alpha)
	=
	\begin{bmatrix}
		\cos\alpha & -\sin\alpha\\
		\sin\alpha & \cos\alpha
	\end{bmatrix}\in \mathbb{R}^{2\times 2}.
	\]

	For the relative displacement $h:=n-m$, the unscaled attention interaction
	satisfies
	$\widetilde{\mathbf q}_m^{\top}\widetilde{\mathbf k}_n
	=
	\mathbf q_m^{\top}\mathbf R_h\mathbf k_n$, where
	$\mathbf R_h=
	\mathbf R_m^{\top}\mathbf R_n=
	\operatorname{blkdiag}
	(\mathbf R(h\theta_1),\ldots,\mathbf R(h\theta_N))$.
	Therefore, writing
	$\mathbf q_m=
	[(\mathbf q_m^{(1)})^{\top},\ldots,
	(\mathbf q_m^{(N)})^{\top}]^{\top}$
	and analogously for $\mathbf k_n$, with
	$\mathbf q_m^{(i)},\mathbf k_n^{(i)}\in\mathbb R^2$, gives
	\begin{equation}
		\mathbf q_m^\top\mathbf R_h\mathbf k_n
		=\sum_{i=1}^{N}
		\left(\mathbf q_m^{(i)}\right)^\top
		\mathbf R(h\theta_i)\mathbf k_n^{(i)}.
		\label{eq:rope_frequency_decomposition}
	\end{equation}
	Each \emph{RoPE pair} therefore refers to a two-dimensional output subspace,
	rather than to an individual trainable parameter. The trainable parameters that
	feed this subspace are the two-entry row slices
	\begin{equation}\label{paracell}
		\mathbf w_{p,i,j}
		=\begin{bmatrix}[\mathbf W_p]_{j,2i-1}\\{}[\mathbf W_p]_{j,2i}\end{bmatrix}
		\in\mathbb R^2,
		\qquad p\in\{Q,K\},\quad j=1,\ldots,d_{\mathrm{model}},
	\end{equation}
	which we call
	\emph{RoPE-aligned parameter cells}. For example,
	$\mathbf q_m^{(i)}
	=
	\sum_j x_{m,j}\mathbf w_{Q,i,j}$.
	Hence, all parameter cells associated with RoPE pair $i$ inherit the same
	frequency $\theta_i$. This shared frequency label provides the parameter-level
	structure used throughout the analysis below.
	For the standard schedule, $\theta_i=b^{-2(i-1)/d_h}$,
	$i=1,\ldots,N$, with base $b>1$~\citep{su2021roformer}.

	\subsection{Positional Response and Sensitivity}
	\label{sec:positional_response}
	Consider a nonzero RoPE-aligned parameter cell
	$\mathbf w\in\mathbb R^2$ in Eq.~\eqref{paracell}. Let
	$r=\|\mathbf w\|_2$ and $\mathbf u=\mathbf w/r$. A local update can either
	change the cell's magnitude or turn its direction, which we represent as
	\begin{equation}
		\mathbf w(s,\phi)
		=
		(1+s)\mathbf R(\phi)\mathbf w,
		\qquad (s>-1).
	\end{equation}
	Here $s$ is the relative scale change and $\phi$ is the turning angle.
	To relate them to an optimizer's Cartesian proposal, define the orthonormal
	directions $\mathbf e_r=\mathbf w/r$ and $\mathbf e_\phi=\mathbf J\mathbf e_r$,
	where $\mathbf J=\left[\begin{smallmatrix}0&-1\\1&0\end{smallmatrix}\right]
	\in\mathbb R^{2\times2}$. Every perturbation $\boldsymbol\xi\in\mathbb R^2$
	has the unique local decomposition
	\[
	  \boldsymbol\xi=r(s\mathbf e_r+\phi\mathbf e_\phi),
	  \qquad s=\frac{\langle\boldsymbol\xi,\mathbf e_r\rangle}{r},
	  \qquad \phi=\frac{\langle\boldsymbol\xi,\mathbf e_\phi\rangle}{r}.
	\]
	The finite scale--turn map realizes this increment to first order.
	Appendix~\ref{app:a1} gives the expansion and its remainder.

	We are interested in how the \emph{direction} of this cell participates in
	RoPE, independently of its magnitude. We therefore normalize the cell and
	measure the change introduced by the relative-position rotation:
	\begin{equation}
		\boldsymbol\psi_{i,h}(\mathbf w)
		:= 	\bigl(\mathbf R(h\theta_i)-\mathbf I\bigr)
		{\mathbf w}/{\|\mathbf w\|_2}.
		\label{eq:normalized_positional_response}
	\end{equation}
	Normalization removes the cell magnitude. Subtracting $\mathbf I$ uses the
	zero-displacement representation as a reference, so
	$\mathbf R(h\theta_i)-\mathbf I$ isolates the change introduced by the
	relative-position rotation. Thus, positive rescaling leaves
	$\boldsymbol\psi_{i,h}$ unchanged,
	whereas a turn remains because
	$\mathbf w(s,\phi)/\|\mathbf w(s,\phi)\|_2=\mathbf R(\phi)\mathbf u$.
	For a fixed displacement $h$, $
	\boldsymbol\psi_{i,h}(\mathbf w(s,\phi))
	-
	\boldsymbol\psi_{i,h}(\mathbf w)
	$
	therefore measures the positional-response change caused by the update, with
	its squared norm measuring the change size. This is a change in the response
	vector, rather than a change in the response vector's norm: a response can
	change direction while retaining the same length. Since token pairs occur at different
	relative displacements, we average this quantity over a distribution $\pi$,
	where $\pi(h)$ is the weight of displacement $h$. We define
	\begin{equation}
		D_i(\phi)
		:=
		\mathbb E_{h\sim\pi}
		\left[
		\left\|
		\boldsymbol\psi_{i,h}(\mathbf w(s,\phi))
		-
		\boldsymbol\psi_{i,h}(\mathbf w)
		\right\|_2^2
		\right].
		\label{eq:positional_drift}
	\end{equation}
	So $D_i(\phi)$ is the average squared positional-response change produced by
	turning a cell of RoPE pair $i$. It depends only on $\phi$, as positive
	rescaling is removed by normalization. The following proposition shows that
	this change is governed by the pair's RoPE frequency and the displacement
	distribution. Its proof is given in Appendix~\ref{app:a1}.

	\begin{proposition}[The same turn has different positional effects]
		\label{prop:frequency_positional_sensitivity}
		Define the positional sensitivity
		\begin{equation}
			S_i:=\mathbb E_{h\sim\pi}
			\left[4\sin^2\left({h\theta_i}/{2}\right)\right].
			\label{eq:positional_sensitivity}
		\end{equation}
		For every nonzero cell associated with pair $i$, every $s>-1$, and every
		$\phi\in\mathbb R$,
		\begin{equation}
			D_i(\phi)
			=4S_i\sin^2(\phi/2)
			=S_i\phi^2+\mathcal O(S_i\phi^4).
			\label{eq:exact_positional_drift}
		\end{equation}
		In particular, positive rescaling alone gives $D_i(0)=0$.
	\end{proposition}

	Proposition~\ref{prop:frequency_positional_sensitivity} has a simple
interpretation. Positive rescaling does not change the normalized positional
response, but turning the cell does. For a small turn $\phi$, the average
squared response change is approximately $S_i\phi^2$, so the root-mean-square
response change scales as $\sqrt{S_i}|\phi|$. Hence, the same parameter-space
turn can produce different positional steps across RoPE pairs. The coefficient
$S_i$ is determined by the fixed RoPE frequency $\theta_i$ and the
relative-distance distribution $\pi$. Because the rotary factor is bounded
and periodic, $S_i$ need not be strictly ordered by frequency alone.

\subsection{An Illustrative Optimization Bottleneck}
\label{sec:positional_bottleneck}

The response calculation above does not assume a training loss. To illustrate
how its sensitivity can affect optimization, consider the local positional
coordinate $z_i=\sqrt{S_i}\phi_i$ for $S_i>0$. As shown in
Appendix~\ref{app:response_lr}, this coordinate measures signed movement along
the linearized response direction. Suppose that the loss has the same
quadratic curvature $a>0$ in this coordinate for every pair:
\begin{equation}
  \ell_i(\phi_i)
  =\frac{a}{2}(z_i-z_i^\star)^2
  =\frac{aS_i}{2}(\phi_i-\phi_i^\star)^2,
  \qquad z_i^\star=\sqrt{S_i}\phi_i^\star.
  \label{eq:illustrative_positional_quadratic}
\end{equation}
The positional-coordinate curvature is identical across pairs,
$\partial^2\ell_i/\partial z_i^2=a$, whereas the turn-coordinate curvature is
$\partial^2\ell_i/\partial\phi_i^2=aS_i$. Thus, even when the loss has the
same curvature in positional-response coordinates, the sensitivity converts
it into different curvatures in turn coordinates.

Gradient descent with a common turn-coordinate learning rate $\eta_\phi>0$
gives the error recurrence
\begin{equation}
  \phi_i^{t+1}-\phi_i^\star
  =(1-\eta_\phi aS_i)(\phi_i^t-\phi_i^\star).
  \label{eq:illustrative_turn_recurrence}
\end{equation}
The error contracts when $|1-\eta_\phi aS_i|<1$. Consequently, contraction
across all positive-sensitivity directions requires
\begin{equation}
  0<\eta_\phi<\frac{2}{aS_{\max}},
  \qquad S_{\max}:=\max_i S_i>0.
  \label{eq:illustrative_shared_step_bound}
\end{equation}
The most sensitive pair therefore limits the common step size. Less-sensitive
pairs may then move more conservatively than their own curvature requires.
For example, choosing $\eta_\phi=1/(aS_{\max})$ makes the error factor for
pair $i$ equal to $1-S_i/S_{\max}$. When $S_i\ll S_{\max}$, this factor is
close to one, so that pair makes slow progress under the same stable step.

\noindent\textbf{Relation to parameter-space updates.}
The example compares a common learning rate in turn coordinates to isolate
the rotary effect. For a Cartesian gradient proposal
$\Delta\mathbf w=-\eta\nabla_{\mathbf w}\ell$ at a cell of radius $r$, the
extracted local turn instead has learning rate $\eta_\phi=\eta/r^2$
(Appendix~\ref{app:response_lr}). Hence, cell norms and the base optimizer's
scaling can introduce additional variation beyond $S_i$. This relation
concerns the local turn of a proposal, not the exact angle of its additive
endpoint.

The quadratic example illustrates a possible optimization bottleneck; it
does not model the full Transformer loss. Section~\ref{sec:loss_level_geometry}
examines how the same rotary structure enters the actual attention-to-loss
geometry, while Section~\ref{sec:pa_step_size} studies how PA changes the
corresponding effective positional learning rates.

\section{How Positional Sensitivity Enters the Training Loss}
\label{sec:loss_level_geometry}

Section~\ref{sec:positional_sensitivity} measures a cell's normalized
positional response. We now address the second issue raised in
Section~\ref{sec:introduction}: does the same rotary structure appear when
cells contribute to attention and the training loss? We first follow a cell
turn into one attention score, then combine its effects across token distances,
and finally weight these score changes by their effect on the loss.
Throughout this section, we fix the chosen head's input activations and all
parameters except its query/key projections. Every cell described in
scale--turn coordinates is nonzero, and all score vectors use a fixed order
of the unmasked attention interactions.

\subsection{How a Cell Turn Changes an Attention Score}
\label{sec:attention_changes}

A cell affects attention through its query or key. Using the cells in
Eq.~\eqref{paracell}, write the query contribution as
$\mathbf q_m^{(i)}=\sum_j x_{m,j}\mathbf w_{Q,i,j}$ and the key contribution as
$\mathbf k_n^{(i)}=\sum_\ell x_{n,\ell}\mathbf w_{K,i,\ell}$.
At relative displacement $h=n-m$, pair $i$ contributes the unscaled score
\begin{equation}
  a_{mn}^{(i)}
  =(\mathbf q_m^{(i)})^\top\mathbf R(h\theta_i)\mathbf k_n^{(i)}.
  \label{eq:block_attention_interaction}
\end{equation}
Thus, perturbing a cell changes the query or key contribution and hence the
attention score.

For each nonzero cell, use the radius $r=\|\mathbf w\|_2$ and the local
scale and turn directions $\mathbf e_r$ and $\mathbf e_\phi$ defined in
Section~\ref{sec:positional_response}.
A cell perturbation is
\[
\boldsymbol\xi_{p,i,j}
=r_{p,i,j}(s_{p,i,j}\mathbf e_{r,p,i,j}
+\phi_{p,i,j}\mathbf e_{\phi,p,i,j}),
\qquad p\in\{Q,K\}.
\]
Write $\delta a_{mn}^{(i)}$ for the first-order score change under these
perturbations. For example, turning only query cell $\mathbf w_{Q,i,j}$
gives $\delta\mathbf q_m^{(i)}
=x_{m,j}\phi_{Q,i,j}\mathbf J\mathbf w_{Q,i,j}$.
Splitting $\mathbf R(h\theta_i)=\mathbf I+
(\mathbf R(h\theta_i)-\mathbf I)$ yields
\begin{equation}
\begin{aligned}
\left.\frac{\partial a_{mn}^{(i)}}{\partial\phi_{Q,i,j}}\right|_0
&=x_{m,j}(\mathbf J\mathbf w_{Q,i,j})^\top
\mathbf R(h\theta_i)\mathbf k_n^{(i)}\\
&=x_{m,j}(\mathbf J\mathbf w_{Q,i,j})^\top\mathbf k_n^{(i)}
+x_{m,j}(\mathbf J\mathbf w_{Q,i,j})^\top
\bigl(\mathbf R(h\theta_i)-\mathbf I\bigr)\mathbf k_n^{(i)}.
\end{aligned}
\label{eq:single_cell_turn_derivative}
\end{equation}
Here $0$ means no additional turn at the current state. The first term in
the split is the response without relative rotation; the second captures how
RoPE changes that response at fixed inputs and parameters. The analogous
key-cell derivative has the same structure. Summing over all query and key
cells gives the following decomposition.

\begin{lemma}[RoPE-specific turning response of one score]
    \label{lem:score_rope_turns}
    For the local perturbations above,
    $\delta a_{mn}^{(i)}
    =\delta a_{\mathrm{rem},mn}^{(i)}
    +\delta a_{\mathrm R,mn}^{(i)}$, where
    \begin{equation}
        \begin{aligned}
            \delta a_{\mathrm R,mn}^{(i)}
            &=
            \sum\nolimits_j x_{m,j}\phi_{Q,i,j}
            (\mathbf J\mathbf w_{Q,i,j})^{\top}
            \bigl(\mathbf R(h\theta_i)-\mathbf I\bigr)
            \mathbf k_n^{(i)} \\
            &\quad+
            \sum\nolimits_\ell x_{n,\ell}\phi_{K,i,\ell}
            (\mathbf q_m^{(i)})^{\top}
            \bigl(\mathbf R(h\theta_i)-\mathbf I\bigr)
            \mathbf J\mathbf w_{K,i,\ell}.
        \end{aligned}
        \label{eq:score_rope_turn_response}
    \end{equation}
    The remainder collects all scale terms and the turn terms with the identity
    rotation. In particular, $\delta a_{\mathrm R,mn}^{(i)}=0$ when
    $\mathbf R(h\theta_i)=\mathbf I$.
\end{lemma}

The first sum in Eq.~\eqref{eq:score_rope_turn_response} collects query-cell
turns, and the second collects key-cell turns. Their sum compares the
first-order turning responses with and without relative rotation. The
remainder retains all scale changes and ordinary identity-rotation turning
terms; its scale terms can still depend on RoPE. Thus no first-order
component is discarded. When $\mathbf R(h\theta_i)=\mathbf I$, the isolated
RoPE-specific turning response vanishes, although the total score derivative
need not vanish. The full cellwise derivation is given in
Appendix~\ref{app:rope_jacobian_construction}.

Crucially, the same operator $\mathbf R(h\theta_i)-\mathbf I$ used in
Section~\ref{sec:positional_sensitivity} now appears in an actual
attention-score derivative, with cell magnitudes and query-key interactions
retained. We next trace its frequency dependence across token distances.

\subsection{How RoPE Weights Changes Across Token Distances}
\label{sec:rotary_weighting}

Keep pair $i$ fixed and collect its query- and key-cell turns into
\begin{equation}
  \boldsymbol\phi_i
  =\bigl(\phi_{Q,i,1},\ldots,\phi_{Q,i,d_{\mathrm{model}}},
  \phi_{K,i,1},\ldots,\phi_{K,i,d_{\mathrm{model}}}\bigr)^\top
  \in\mathbb R^{2d_{\mathrm{model}}}.
  \label{eq:pair_turn_vector}
\end{equation}
These entries are turning angles, not parameter values, and need not be equal.
Let $\mathcal I$ contain the head's unmasked interactions and let
$n_{\mathrm{att}}=|\mathcal I|>0$. At fixed inputs and parameters,
Eq.~\eqref{eq:score_rope_turn_response} is linear in the angles. Its
coefficients define $\mathbf J_{\mathrm R,i}\in
\mathbb R^{n_{\mathrm{att}}\times2d_{\mathrm{model}}}$ through
\begin{equation}
  [\mathbf J_{\mathrm R,i}\boldsymbol\phi_i]_{(m,n)}
  =\delta a_{\mathrm R,mn}^{(i)},\qquad (m,n)\in\mathcal I.
  \label{eq:score_turn_jacobian_definition}
\end{equation}
Each row corresponds to one attention interaction, and each column to one
cell turn. The product gives the isolated RoPE-specific first-order changes
of all scores.

For a fixed displacement $h$, define
$\mathcal I_h=\{(m,n)\in\mathcal I:n-m=h\}$ and $n_h=|\mathcal I_h|$.
For every nonempty group, the row submatrix
$\mathbf J_{\mathrm R,i,h}$ has shape $n_h\times2d_{\mathrm{model}}$.
Its query- and key-cell coefficients are
\begin{align}
		[\mathbf J_{\mathrm R,i,h}]_{(m,n),(Q,j)}
		&=x_{m,j}(\mathbf J\mathbf w_{Q,i,j})^\top
		(\mathbf R(h\theta_i)-\mathbf I)\mathbf k_n^{(i)},
		\label{eq:JR_query_entries}\\
		[\mathbf J_{\mathrm R,i,h}]_{(m,n),(K,\ell)}
		&=x_{n,\ell}(\mathbf q_m^{(i)})^\top
		(\mathbf R(h\theta_i)-\mathbf I)\mathbf J\mathbf w_{K,i,\ell}.
		\label{eq:JR_key_entries}
	\end{align}
The exact planar identity
\begin{equation}
			\mathbf R(\alpha)-\mathbf I
			=2\sin(\alpha/2)\,\mathbf R(\alpha/2)\mathbf J
			\label{eq:rotation_difference_factorization}
		\end{equation}
separates the common scalar $2\sin(h\theta_i/2)$ from the remaining
length-preserving rotation. Define the remaining matrix $\mathbf G_{i,h}$
entry by entry:
\begin{align}
		[\mathbf G_{i,h}]_{(m,n),(Q,j)}
		&=x_{m,j}(\mathbf J\mathbf w_{Q,i,j})^\top
		\mathbf R(h\theta_i/2)\mathbf J\mathbf k_n^{(i)},
		\label{eq:G_query_entries}\\
		[\mathbf G_{i,h}]_{(m,n),(K,\ell)}
		&=x_{n,\ell}(\mathbf q_m^{(i)})^\top
		\mathbf R(h\theta_i/2)\mathbf J(\mathbf J\mathbf w_{K,i,\ell}).
		\label{eq:G_key_entries}
	\end{align}
It has the same shape and ordering as $\mathbf J_{\mathrm R,i,h}$. These
entries are defined directly, rather than by division by the rotary scalar,
so they remain well defined when that scalar is zero. They retain the input
activations, cell norms, query-key interactions, and the remaining
frequency-dependent rotation.

To average across distances, set $\pi(h)=n_h/n_{\mathrm{att}}$ for nonempty
groups. This weights each interaction equally, giving more frequent distances
more weight. We use the same $\pi$ to evaluate $S_i$ in
Section~\ref{sec:positional_sensitivity}; these are distance weights, \mbox{not attention probabilities.}

\begin{lemma}[Rotary weighting of attention-score responses]
  \label{lem:bandwise_frequency_factorization}
  Fix pair $i$ and use the matrices and distance weights defined above.
  For every $h$ with $n_h>0$, the response factorization and the
  distance-averaged squared response are
  \begin{equation}
    \begin{aligned}
      &\mathbf J_{\mathrm R,i,h}
        =2\sin(h\theta_i/2)\,\mathbf G_{i,h},\\[5pt]
      &\frac{\mathbf J_{\mathrm R,i}^{\top}\mathbf J_{\mathrm R,i}}
        {n_{\mathrm{att}}}
        =\mathbb E_{h\sim\pi}\!\left[
          4\sin^2(h\theta_i/2)
          \frac{\mathbf G_{i,h}^{\top}\mathbf G_{i,h}}{n_h}
        \right].
    \end{aligned}
    \label{eq:rope_band_frequency_factorization}
  \end{equation}
\end{lemma}

The first line of Eq.~\eqref{eq:rope_band_frequency_factorization} separates
the shared rotary amplitude at distance $h$ from the remaining response
matrix. The second line averages the corresponding squared responses,
with weights $\pi(h)=n_h/n_{\mathrm{att}}$.
The first identity follows from Eq.~\eqref{eq:rotation_difference_factorization}.
Because the distance groups contain disjoint rows and exhaust $\mathcal I$,
their Gram matrices add:
\begin{equation}
			\mathbf J_{\mathrm R,i}^\top\mathbf J_{\mathrm R,i}
			=\sum_{h:n_h>0}\mathbf J_{\mathrm R,i,h}^\top\mathbf J_{\mathrm R,i,h}
			=\sum_{h:n_h>0}4\sin^2(h\theta_i/2)\,
			\mathbf G_{i,h}^\top\mathbf G_{i,h}.
			\label{eq:rope_band_gram_sum}
		\end{equation}
Dividing by $n_{\mathrm{att}}$ gives the second identity in
Eq.~\eqref{eq:rope_band_frequency_factorization}. The detailed verification
is in Appendix~\ref{app:rope_frequency_curvature}.

Thus the rotary weights $4\sin^2(h\theta_i/2)$ identified in
Section~\ref{sec:positional_sensitivity} also weight actual attention-score
derivatives, and their mean is $S_i$. Opposite signed displacements have the
same squared weight, while self-interactions have zero rotary weight and
still contribute to the normalization. Since $\mathbf G_{i,h}$ retains
model-, input-, and frequency-dependent factors, its average cannot in
general be factored into $S_i$ times an unweighted geometry. The sensitivity
$S_i$ therefore exposes a known rotary factor without determining the entire
score response. We next account for how the loss \mbox{weights that response.}

\subsection{From Attention-Score Changes to Loss Curvature}
\label{sec:attention_to_loss}

Equal-sized score changes need not affect the downstream loss equally.
Let $\mathbf a\in\mathbb R^{n_{\mathrm{att}}}$ collect the total unscaled
scores $a_{mn}=\sum_i a_{mn}^{(i)}$ in the interaction order used above.
Let $\mathbf y(\mathbf a)\in\mathbb R^{d_{\mathrm{out}}}$ collect the output
logits with all other inputs fixed, where $d_{\mathrm{out}}$ is the number
of logit coordinates. Let $\ell(\mathbf y)$ be a twice continuously
differentiable convex output loss, such as cross-entropy. The Jacobian
$\mathbf J_y=\partial\mathbf y/\partial\mathbf a\in
\mathbb R^{d_{\mathrm{out}}\times n_{\mathrm{att}}}$ maps score changes to
logit changes. Define the local loss weighting
\begin{equation}
  \mathbf B_a:=\mathbf J_y^\top\nabla_{\mathbf y}^2\ell\,\mathbf J_y
  \succeq0.
  \label{eq:loss_weight_on_scores}
\end{equation}
Here $\mathbf B_a\in\mathbb R^{n_{\mathrm{att}}\times n_{\mathrm{att}}}$
is positive semidefinite, and $\nabla_{\mathbf y}^2\ell$ weights the
quadratic effect of a logit change on the loss. For a score perturbation
$\delta\mathbf a\in\mathbb R^{n_{\mathrm{att}}}$, Taylor expansion along
the linearized output change gives
\begin{equation}
	\ell(\mathbf y+\varepsilon\mathbf J_y\delta\mathbf a)
	=\ell(\mathbf y)
	+\varepsilon(\nabla_{\mathbf y}\ell)^\top\mathbf J_y\delta\mathbf a
	+\frac{\varepsilon^2}{2}\delta\mathbf a^\top\mathbf B_a\delta\mathbf a
	+o(\varepsilon^2).
	\label{eq:linearized_output_loss_expansion}
\end{equation}
Consequently, $\tfrac12\delta\mathbf a^\top\mathbf B_a\delta\mathbf a$
is the quadratic cost in the linearized score-to-output model. This
generalized Gauss--Newton (GGN) construction retains output-loss curvature,
rather than the full nonlinear task Hessian
\citep{schraudolph2002fast,martens2020natural}. The usual
$1/\sqrt{d_h}$ attention scaling is included in the downstream map.

\noindent\textbf{Loss weighting of one pair's RoPE-specific response.}
Substituting $\delta\mathbf a=\mathbf J_{\mathrm R,i}\boldsymbol\phi_i$
gives
\begin{equation}
  \mathbf H_{\mathrm R,i}
  :=\mathbf J_{\mathrm R,i}^{\top}\mathbf B_a\mathbf J_{\mathrm R,i}.
  \label{eq:gn_definition}
\end{equation}
The matrix $\mathbf H_{\mathrm R,i}\in
\mathbb R^{2d_{\mathrm{model}}\times2d_{\mathrm{model}}}$ acts on pair $i$'s
turn coordinates. Its quadratic form measures the squared size of the
isolated RoPE-specific score changes after loss weighting. We bound it in
two stages. The constant $\Gamma_i$ bounds the average squared response of
$\mathbf G_{i,h}$ to a unit turn vector within each distance group, after
separating the explicit rotary factor. The constant $\beta$ bounds the
subsequent loss weighting by $\mathbf B_a$. These constants are used only
in the analysis and need not be estimated to compute PA.

\begin{proposition}[Loss-weighted RoPE response and its sharpness]
  \label{prop:rope_objective_geometry}
  Suppose $0\preceq\mathbf B_a\preceq\beta\mathbf I$ and
  $\mathbf G_{i,h}^{\top}\mathbf G_{i,h}/n_h\preceq\Gamma_i\mathbf I$
  for every nonempty distance group, where $\beta,\Gamma_i\geq0$.
  Here $\preceq$ denotes the positive semidefinite order. Then every
  turn vector $\boldsymbol\phi_i\in\mathbb R^{2d_{\mathrm{model}}}$ satisfies
  \begin{equation}
    0\leq\boldsymbol\phi_i^\top\mathbf H_{\mathrm R,i}\boldsymbol\phi_i
    \leq n_{\mathrm{att}}\beta\Gamma_i S_i\|\boldsymbol\phi_i\|_2^2.
    \label{eq:rope_band_gn_bounds}
  \end{equation}
  Moreover, the linear dependence on $S_i$ is order-sharp: a family of
  RoPE attention models with cross-entropy loss matches this bound up to
  constant factors as $S_i\to0^+$.
\end{proposition}

The bound separates the turn magnitude $\|\boldsymbol\phi_i\|_2^2$ from the
known rotary factor $S_i$ and the model- and data-dependent factors
$\beta,\Gamma_i$. Its upper-bound proof is given in
Appendix~\ref{app b.3.1}, with the explicit sharpness construction in
Appendix~\ref{app:rope_sharpness}.
The loss weight may couple scores at different distances: the bound does
not require $\mathbf B_a$ to be block diagonal.

The full Q/K-block GGN also includes scale changes and the turning
responses of all pairs. To make their interaction explicit, collect the
Cartesian Q/K perturbations in $\boldsymbol\xi\in
\mathbb R^{4Nd_{\mathrm{model}}}$, as in
Appendix~\ref{app:full_gn_geometry}. Let $\mathbf J_a$ be the full score
Jacobian and $\mathbf J_{\mathrm{rem}}$ the remainder map from
Lemma~\ref{lem:score_rope_turns}, both of shape
$n_{\mathrm{att}}\times4Nd_{\mathrm{model}}$. Define the full $4Nd_{\mathrm{model}}\times4Nd_{\mathrm{model}}$ GGN matrix
$\mathbf H_{\mathrm{GN}}=\mathbf J_a^\top\mathbf B_a\mathbf J_a$.
Lemma~\ref{lem:bandwise_rope_aggregation} then gives
\[
  \boldsymbol\xi^\top\mathbf H_{\mathrm{GN}}\boldsymbol\xi
  =\left\|\mathbf J_{\mathrm{rem}}\boldsymbol\xi
    +\sum_i\mathbf J_{\mathrm R,i}\boldsymbol\phi_i\right\|_{\mathbf B_a}^2,
  \qquad \|\mathbf v\|_{\mathbf B_a}^2:=\mathbf v^\top\mathbf B_a\mathbf v.
\]
Here $\boldsymbol\phi_i$ is the turn vector extracted from
$\boldsymbol\xi$ at the current state, and
$\mathbf v\in\mathbb R^{n_{\mathrm{att}}}$ denotes a score change.
The loss therefore weights the combined score changes. Cross terms may
reinforce or cancel one another, so the isolated matrix
$\mathbf H_{\mathrm R,i}$ is not an independent additive curvature block.
Under its stated boundedness assumptions,
Proposition~\ref{prop:full_gn_upper_bound} controls these interactions while
retaining $S_i$-weighted turning terms in an upper bound for the complete
Q/K block.

The construction in Appendix~\ref{app:rope_sharpness} further shows that the
same linear $S_i$ order is attained along a full Q/K-block direction in a
causal softmax-attention model with cross-entropy loss. Along this direction,
the isolated RoPE-specific response and the full score response coincide,
and the remaining bound constants stay uniformly bounded as $S_i\to0^+$.
Thus the sensitivity scale can be realized in the loss-weighted geometry of
an explicit attention model, and its small-$S_i$ order cannot be uniformly
improved under the stated assumptions. This is an attainability result,
not a claim that total curvature is proportional to $S_i$ in every model or
direction. Together, these results motivate calibrating turns by $S_i$
rather than treating them uniformly in Section~\ref{sec:practical_pa}.

	\section{Position-Aware Preconditioning}
\label{sec:practical_pa}

Sections~\ref{sec:positional_sensitivity} and~\ref{sec:loss_level_geometry}
identify a computable rotary factor in positional responses and in a
loss-weighted response bound. We now use this structure to preserve the base
optimizer's scale update while calibrating its turn. We first derive the
local correction and specify its finite implementation and profiles, then
examine effective positional learning rates and a conditional step-size
benefit, and finally establish convergence of the ideal gradient update.

\subsection{From a Local Quadratic Model to the PA Update}
\label{sec:pa_minimal_correction}
\label{sec:practical_pa_gradient}

Equal turns can produce unequal positional changes, while positive rescaling
leaves the normalized response unchanged. PA therefore uses different turning
multipliers across pairs, preserving the local scale component of the base
proposal. For a nonzero cell $\mathbf w$ of pair $i$, recall
$r=\|\mathbf w\|_2$, $\mathbf e_r=\mathbf w/r$, and
$\mathbf e_\phi=\mathbf J\mathbf e_r$. Let $f(\mathbf W)$ be the training
objective, $\mathbf g=\nabla_{\mathbf w}f(\mathbf W)$ its cell gradient,
and $\boldsymbol\xi\in\mathbb R^2$ a candidate parameter increment.

\noindent\textbf{The local correction.}
To balance predicted loss reduction against step size, use
\begin{equation}
	m_i(\boldsymbol\xi)
	=\mathbf g^\top\boldsymbol\xi
	+\frac{1}{2\eta} \|\boldsymbol\xi\|_2^2
	+\frac{1}{2\eta} \kappa S_i
	\langle\boldsymbol\xi,\mathbf e_\phi\rangle^2,
	\qquad \eta>0,\quad\kappa\geq0.
	\label{eq:pa_quadratic_step_model}
\end{equation}
The linear term predicts the loss change. The ordinary quadratic term
controls the step and, on its own, recovers gradient descent. The additional
term increases the relative turning cost from $1$ to $1+\kappa S_i$ while
leaving the scale cost unchanged. This is a chosen quadratic step model;
it is not the exact task Hessian or an additional training loss.
Here $\langle\boldsymbol\xi,\mathbf e_\phi\rangle=r\phi$ is a turning
displacement. Appendix~\ref{app:local_loss_model} derives the equivalent
relative-coordinate formulations and their $S_i\phi^2$ penalty.
Define the analytic multiplier $p_i=p_i^{\mathrm{ana}}:=(1+\kappa S_i)^{-1}$
and the corresponding cell operator
\[
	\mathbf P_i(\mathbf w)
	=\mathbf e_r\mathbf e_r^\top+p_i\mathbf e_\phi\mathbf e_\phi^\top.
\]
Minimizing Eq.~\eqref{eq:pa_quadratic_step_model} then gives
\begin{equation}
	\boldsymbol\xi^\star=-\eta\mathbf P_i(\mathbf w)\mathbf g.
	\label{eq:pa_local_preconditioner}
\end{equation}
Thus scale retains step coefficient $\eta$, while turn uses
$\eta p_i^{\mathrm{ana}}$. When $\kappa S_i$ is small, the multiplier stays
near one. The local basis follows the current cell, so the correction acts
on its turn rather than uniformly scaling the entire pair.
Section~\ref{sec:pa_step_size} quantifies how this correction balances
effective positional learning rates.

\noindent\textbf{Applying PA to any base proposal.}
In practice, the base optimizer first forms a signed Cartesian increment
$\boldsymbol\Delta^{\mathrm{base}}$, including learning-rate scaling but
excluding decoupled weight decay. The analytic correction has the \mbox{equivalent minimal-change formulation}
\begin{equation}
	\min_{\boldsymbol\xi\in\mathbb R^2}
	\left\{\tfrac12\|\boldsymbol\xi-\boldsymbol\Delta^{\mathrm{base}}\|_2^2
	+\tfrac\kappa2 S_i\langle\boldsymbol\xi,\mathbf e_\phi\rangle^2\right\}.
	\label{eq:pa_cartesian_proximal}
\end{equation}
Its unique solution is
$\boldsymbol\xi^{\mathrm{PA}}=\mathbf P_i\boldsymbol\Delta^{\mathrm{base}}$.
The first term keeps the corrected increment close to the original proposal;
the second penalizes its sensitivity-weighted turning component. Hence this
formulation applies even when the proposal is not a raw gradient. For
$\boldsymbol\Delta^{\mathrm{base}}=-\eta\mathbf g$, completing the square
recovers the same minimizer as Eq.~\eqref{eq:pa_quadratic_step_model}.
The coordinate equivalences and derivation are in
Appendix~\ref{app:local_loss_model}.

\noindent\textbf{From a local increment to the finite update.}
The operator above specifies a corrected local increment. First extract the
base proposal's relative scale and turn:
\[
  s_A=\frac{\langle\boldsymbol\Delta^{\mathrm{base}},\mathbf e_r\rangle}{r},
  \qquad
  \phi_A=\frac{\langle\boldsymbol\Delta^{\mathrm{base}},\mathbf e_\phi\rangle}{r}.
\]
The finite scale--rotation step preserves the scale change and attenuates the turn:
\begin{equation}
  \widehat{\mathbf w}=(1+s_A)\mathbf R(p_i\phi_A)\mathbf w.
  \label{eq:pa_base_local_coordinates}
\end{equation}
For $s_A>-1$, the cell's length changes by $1+s_A$ and its direction by
$p_i\phi_A$. For small relative steps,
\[
\widehat{\mathbf w}
=\mathbf w+\mathbf P_i\boldsymbol\Delta^{\mathrm{base}}
+\mathcal O\!\left(\frac{\|\boldsymbol\Delta^{\mathrm{base}}\|_2^2}{r}\right).
\]
The tangent correction is exact, while this finite realization differs from
Cartesian addition at second order. In particular, $p_i=1$ recovers the
additive base update only to first order. The convergence proof retains
this finite-map difference. The same operator and finite map can be used
with any fixed multiplier $0<p_i\leq1$; the profile determines that multiplier.

\noindent\textbf{Analytic and practical profiles.}
The analytic rule uses the sensitivity $S_i$ and strength $\kappa$ in
Eq.~\eqref{eq:pa_local_preconditioner}. To distinguish strengths in this
comparison, write $\kappa_{\mathrm{ana}}$ for that strength and
$\kappa_{\mathrm{LF}}$ for the practical low-frequency surrogate.
For a fixed finite displacement distribution $\pi$, define the moments
$\mu_k:=\mathbb E_\pi[h^k]$ for $k\in\{2,4\}$. The pointwise Taylor expansion is
\[
  4\sin^2(h\theta_i/2)=h^2\theta_i^2+\mathcal O(h^4\theta_i^4).
\]
Averaging over displacements gives the low-frequency sensitivity
\begin{equation}
		S_i=\mu_2\theta_i^2+\mathcal O(\mu_4\theta_i^4),
		\qquad\theta_i\to0.
		\label{eq:low_frequency_sensitivity}
	\end{equation}
The leading-order substitution motivates the standard PA profile used in
the experiments,
\begin{equation}
  p_i^{\mathrm{LF}}=\frac{1}{1+\kappa_{\mathrm{LF}}\theta_i^2}.
  \label{eq:practical_pa_multiplier}
\end{equation}
Its strength matches the analytic rule at leading order when
\begin{equation}
  \kappa_{\mathrm{LF}}=\mu_2\kappa_{\mathrm{ana}}.
  \label{eq:pa_profile_strength_conversion}
\end{equation}
The approximation concerns small relevant rotary angles; across the full
frequency grid, this is a practical surrogate for the analytic sensitivity.
Equal numerical values of $\kappa_{\mathrm{ana}}$ and
$\kappa_{\mathrm{LF}}$ generally do not give matched attenuation. In
experimental reporting, $\kappa$ denotes the practical strength
$\kappa_{\mathrm{LF}}$; the analytic analysis below continues to use
$\kappa$ for $\kappa_{\mathrm{ana}}$.

%
The analytic and practical PA multipliers are precomputed and cached.
Their relationship, including the strength conversion and special cases,
is explained in Appendix~\ref{app:pa_profiles}.

\noindent\textbf{Algorithm and implementation.}
Algorithm~\ref{alg:pa_gradient} puts these steps together.
The base direction is bias-corrected Adam for PA-AdamW, or Muon's direction
after momentum, Newton--Schulz orthogonalization, and shape scaling for
PA-Muon. PA then changes the local Q/K cell updates, so the final proposal
need not retain matrix orthogonality. In half-split RoPE storage, each cell
pairs rows $(i,i+d_h/2)$ within a head and input column; Eq.~\eqref{paracell}
uses the equivalent adjacent ordering after permutation. Each $p_i$ is
shared across cells with the same frequency, while their local bases follow
their current parameters. PA adds linear Q/K arithmetic and a cached
profile, with no extra forward/backward pass or per-parameter optimizer state.
Appendix~\ref{app:implementation} specifies the numerical radius safeguard
and the decay rule. The ideal finite-map analysis below excludes both the
radius floor and the separate decoupled decay term.

\begin{algorithm}[t]
  \caption{Position-Aware Preconditioning (ideal nonzero-cell form)}
  \label{alg:pa_gradient}
  \begin{algorithmic}[1]
    \REQUIRE Parameters $\mathbf W_0$, base optimizer $\mathcal A$ with
    parameter groups $g$, learning rates $\eta_{t,g}$, decay coefficients
    $\omega_g$, $T$ updates, and cached multipliers $\{p_i\}\subset(0,1]$
    (default: Eq.~\eqref{eq:practical_pa_multiplier}; all cells nonzero,
    relative scale $s>-1$)
    \FOR{$t=0,\ldots,T-1$}
      \STATE For each group $g$, form the signed base increment
      $\boldsymbol\Delta_{t,g}^{\mathrm{base}}=-\eta_{t,g}\mathbf d_{t,g}$
      using the direction supplied by $\mathcal A$, before decoupled decay;
      retain $\mathbf W_t$.
      \FOR{each cell $\mathbf w_{p,i,j}$ in Eq.~\eqref{paracell}, over all heads,
      $p\in\{Q,K\}$, $i=1,\ldots,N$, and $j=1,\ldots,d_{\mathrm{model}}$}
        \STATE $\mathbf w\leftarrow\mathbf w_{p,i,j}$,
        $r\leftarrow\|\mathbf w\|_2$,
        $\mathbf e_r\leftarrow\mathbf w/r$,
        $\mathbf e_\phi\leftarrow\mathbf J\mathbf e_r$
        \STATE $s\leftarrow
        \langle\boldsymbol\Delta_{p,i,j}^{\mathrm{base}},\mathbf e_r\rangle/r$,
        $\phi\leftarrow p_i
        \langle\boldsymbol\Delta_{p,i,j}^{\mathrm{base}},\mathbf e_\phi\rangle/r$
        \STATE $\widehat{\mathbf w}_{p,i,j}\leftarrow(1+s)\mathbf R(\phi)\mathbf w$
      \ENDFOR
      \STATE For all other parameters, set
      $\widehat{\mathbf W}_{\mathrm{other}}\leftarrow
      \mathbf W_{t,\mathrm{other}}+\boldsymbol\Delta_{t,\mathrm{other}}^{\mathrm{base}}$.
      Assemble each $\widehat{\mathbf W}_g$ from its updated cells and remaining parameters.
      \STATE For each group $g$, commit
      $\mathbf W_{t+1,g}\leftarrow\widehat{\mathbf W}_g
      -\eta_{t,g}\omega_g\mathbf W_{t,g}$ using the retained pre-update parameters
      ($\omega_g=0$ when decay is unused).
    \ENDFOR
  \end{algorithmic}
\end{algorithm}

\subsection{Balancing Effective Positional Learning Rates}
\label{sec:pa_step_size}

Section~\ref{sec:pa_minimal_correction} specifies how PA corrects a turn.
We now examine how this correction balances positional learning rates across
RoPE pairs. To isolate the rotary effect, compare local response-gradient
updates with the same turn-coordinate learning rate $\eta_\phi>0$. In the linearized
positional coordinate $z_i=\sqrt{S_i}\phi_i$ from
Section~\ref{sec:positional_bottleneck}, the coefficient multiplying the
local loss gradient is the effective positional learning rate. Without
correction and with analytic PA, respectively, it is
\begin{equation}
		\eta_{i,\mathrm{base}}^{\mathrm{pos}}=\eta_\phi S_i,
		\qquad
		\eta_{i,\mathrm{PA}}^{\mathrm{pos}}
		=\eta_\phi p_i^{\mathrm{ana}}S_i
		=\eta_\phi {S_i}/{(1+\kappa S_i)}.
		\label{eq:pa_effective_positional_factor}
	\end{equation}
The chain rule contributes the response derivative once to the turn gradient
and once to the conversion back to the positional coordinate, giving $S_i$;
PA scales the resulting turn by $p_i$. Appendix~\ref{app:response_lr} gives
the complete local derivation.

\begin{proposition}[More balanced effective positional learning rates]
  \label{prop:pa_positional_rate_balance}
  For fixed sensitivities, a common $\eta_\phi>0$, and analytic PA with
  $\kappa\geq0$, any two pairs with $S_i\geq S_j>0$ satisfy
  \begin{equation}
      1\leq
      \frac{\eta_{i,\mathrm{PA}}^{\mathrm{pos}}}
      {\eta_{j,\mathrm{PA}}^{\mathrm{pos}}}
      =\frac{S_i}{S_j}\frac{1+\kappa S_j}{1+\kappa S_i}
      \leq\frac{S_i}{S_j}
      =\frac{\eta_{i,\mathrm{base}}^{\mathrm{pos}}}
      {\eta_{j,\mathrm{base}}^{\mathrm{pos}}}.
    \label{eq:pa_response_ratio_compression}
  \end{equation}
  The upper inequality is strict when $\kappa>0$ and $S_i>S_j$.
\end{proposition}

More sensitive pairs receive stronger attenuation, bringing the rate ratios
closer to one without reversing their order. For $\kappa S_i\gg1$, the rates
approach the common scale $\eta_\phi/\kappa$, rather than becoming exactly
equal at finite correction strength. Stronger correction also reduces
the absolute rates, so greater balance alone does not imply faster training.
The proof and quantitative near-equality bounds are in
Appendix~\ref{app:pa_response_calibration}.

\noindent\textbf{Connection to a shared training step.}
A claim about the actual training loss additionally requires the local
finite-update upper bound in Assumption~\ref{ass:conditional_loss_bound},
stated in Appendix~\ref{app:conditional_conditioning}. This bound has a
background coefficient $L_0>0$ and an additional turning coefficient
$\rho S_i$, where $\rho\geq0$. Choosing $\kappa=\rho/L_0$ gives
\begin{equation}
  p_i^{\mathrm{ana}}(L_0+\rho S_i)=L_0
  \qquad\text{for every pair }i.
  \label{eq:pa_matched_turn_curvature}
\end{equation}
All turning directions then have the same coefficient in the preconditioned
quadratic upper model. Under the conditions of
Proposition~\ref{prop:profile_conditioning}, the sufficient global step-size
bound for the ideal gradient update changes from $1/(L_0+\rho S_{\max})$
to $1/L_0$, relative to $p_i=1$ with the same finite map.
Here $S_{\max}:=\max_i S_i$, and the step must remain within the assumed
neighborhood. This is a conditional relaxation of a step-size restriction;
it does not establish equal true curvatures or guaranteed acceleration.
The complete definitions, assumptions, and proof remain in
Appendix~\ref{app:conditional_conditioning}.

The rate comparison holds at matched $\eta_\phi$. Cartesian gradient descent
has $\eta_\phi=\eta/r^2$, so cell norms and base-optimizer scaling can add
other variation. The ratio guarantee concerns analytic PA; the practical
$\theta_i^2$ rule approximates it in the low-frequency regime with the strength
conversion in Eq.~\eqref{eq:pa_profile_strength_conversion}. No exact ratio
guarantee is asserted for that surrogate over the full grid.

\subsection{Convergence Guarantees}
\label{sec:theoretical_analysis}

The conditional step-size comparison above describes a possible benefit.
We separately analyze the ideal finite update with the raw-gradient proposal
$\boldsymbol\Delta_t^{\mathrm{base}}=-\eta\nabla f(\mathbf W_t)$, without
the numerical radius floor or separate decoupled weight decay. This result
uses smoothness and a positive cell-radius lower bound; it does not require
Assumption~\ref{ass:conditional_loss_bound}.

\begin{theorem}[First-order convergence of PA]
		\label{thm:pa_convergence}
		Let $f$ be continuously differentiable, bounded below by $f_{\inf}$, and
		have an $L$-Lipschitz gradient with $L>0$. Consider the ideal finite update
		in Eq.~\eqref{eq:pa_base_local_coordinates} with
		$\boldsymbol\Delta_t^{\mathrm{base}}=-\eta\nabla f(\mathbf W_t)$.
		Fix $p_i\in[p_{\min},1]$ with $p_{\min}>0$, and assume every visited
		RoPE-aligned cell has norm at least $r_{\min}>0$.
		There is a threshold $\eta_0>0$, specified in
		Eq.~\eqref{eq:deterministic_stepsize}, such that, for
		$0<\eta\leq\eta_0$ and every integer $T\geq1$,
		\begin{equation}
			\min\nolimits_{0\leq t<T}\|\nabla f(\mathbf W_t)\|_2^2
			\leq \frac{2[f(\mathbf W_0)-f_{\inf}]}{\eta p_{\min}T}.
			\label{eq:pa_rate}
		\end{equation}
	\end{theorem}

Theorem~\ref{thm:pa_convergence} preserves the standard $O(1/T)$ bound on
the minimum squared gradient norm for the deterministic gradient specialization.
The proof accounts for the finite scale--rotation update, including its
second-order difference from Cartesian addition. The factor $p_{\min}^{-1}$
reflects the weakest retained update coefficient in this general bound;
stronger attenuation can enlarge the bound's constant.
Appendix~\ref{app:metric_convergence_proofs} gives the explicit threshold
$\eta_0$ and the proof, using Lemma~\ref{lem:pa_finite_descent} in
Appendix~\ref{app:metric_retraction_framework}. This result establishes
first-order stationarity and does not assert a faster convergence rate.
The possible conditioning benefit and empirical training gains are examined
in Section~\ref{sec:pa_step_size} and Section~\ref{sec:experiments}, respectively.

Theorem~\ref{thm:stochastic_pa_metric} in
Appendix~\ref{app:pa_stochastic} treats unbiased stochastic gradients.
It assumes conditionally unbiased gradient estimates and controlled noise,
together with the stated cell-radius and gradient bounds and admissibility
of every realized finite step. Its bound on the expected average squared
gradient norm separates an $O(1/(\eta T))$ optimization term from an
$O(\eta\sigma^2)$ noise term. The theorem's horizon-dependent step size
yields the standard $O(T^{-1/2})$ rate \mbox{under these assumptions.}

Theorem~\ref{thm:general_base_direction} in
Appendix~\ref{app:pa_general_directions} extends the finite-map analysis to
more general, possibly biased or adaptive base directions. It requires
descent alignment of the direction \emph{after} PA correction and a
corresponding second-moment bound; the resulting rate explicitly depends on
these alignment, moment, and noise constants. This extension provides a
conditional framework for momentum or adaptive proposals, rather than an
unconditional convergence theorem for the reported AdamW or Muon runs.

\section{Experiments}
\label{sec:experiments}

We evaluate whether PA accelerates pretraining with low additional cost,
whether its component comparisons support the use of RoPE-aligned
corrections, and whether the final checkpoints retain downstream quality.
We compare AdamW and Muon with their PA counterparts.

\subsection{Experimental Setup}
\label{sec:main_experimental_setup}

\begin{figure*}[t]
    \centering
    \includegraphics[width=0.24\textwidth]{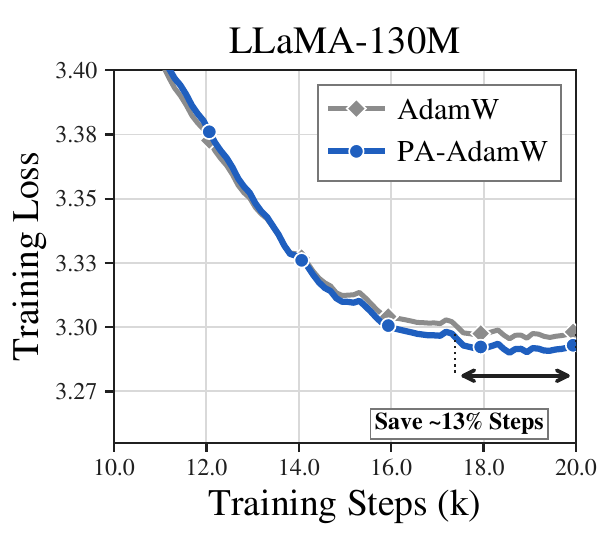}%
    \includegraphics[width=0.24\textwidth]{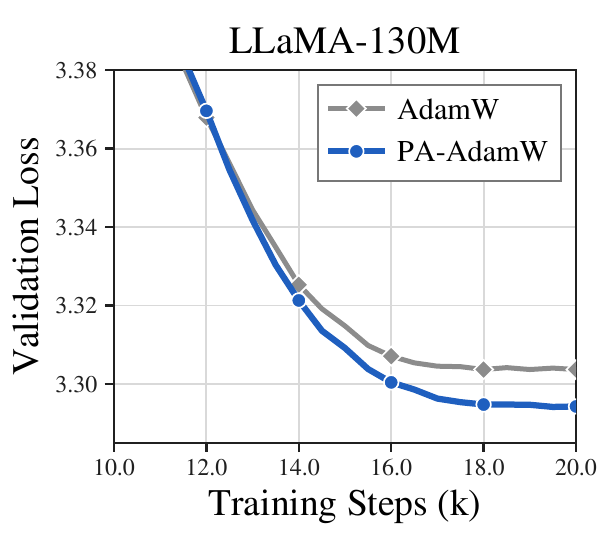}%
    \includegraphics[width=0.24\textwidth]{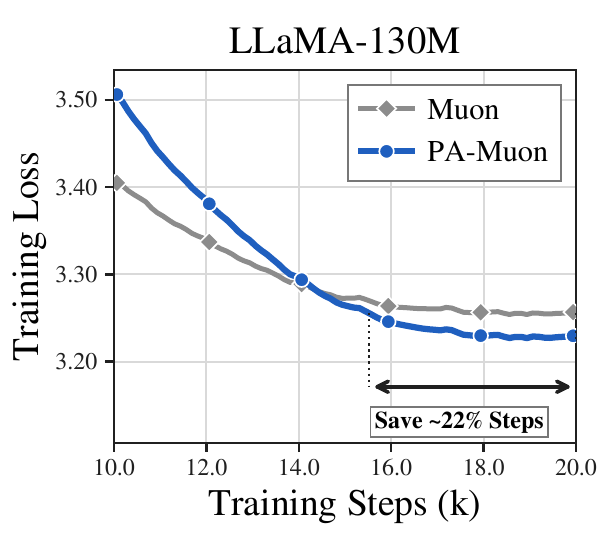}%
    \includegraphics[width=0.24\textwidth]{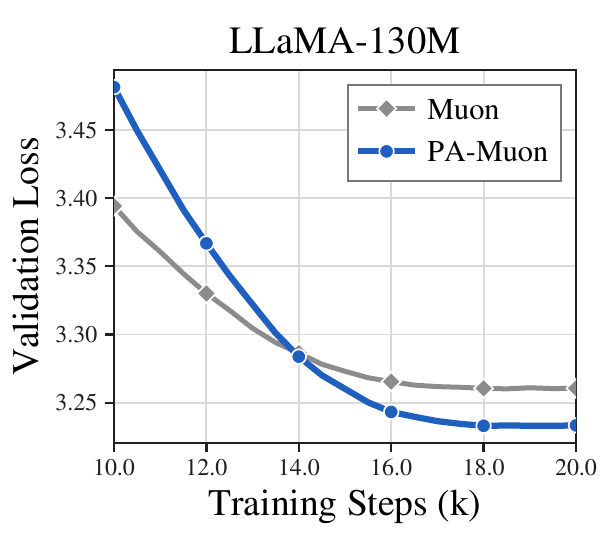}

    \includegraphics[
        width=0.24\textwidth,
        trim=3pt 0pt 3pt 0pt,
        clip
    ]{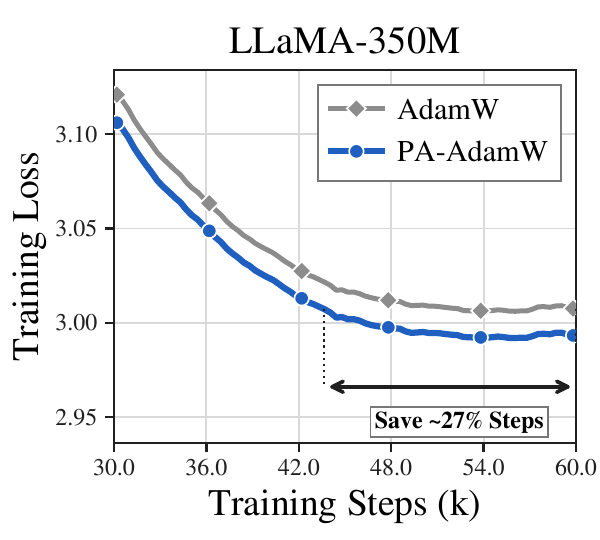}%
    \includegraphics[
        width=0.24\textwidth,
        trim=3pt 0pt 3pt 0pt,
        clip
    ]{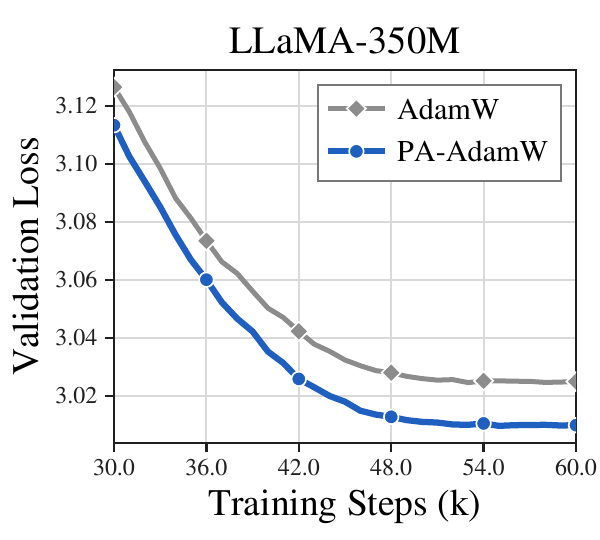}%
    \includegraphics[
        width=0.24\textwidth,
        trim=3pt 0pt 3pt 0pt,
        clip
    ]{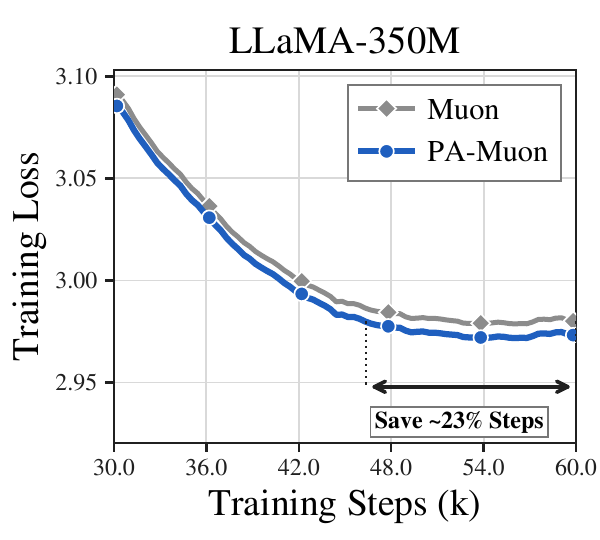}%
    \includegraphics[
        width=0.24\textwidth,
        trim=3pt 0pt 3pt 0pt,
        clip
    ]{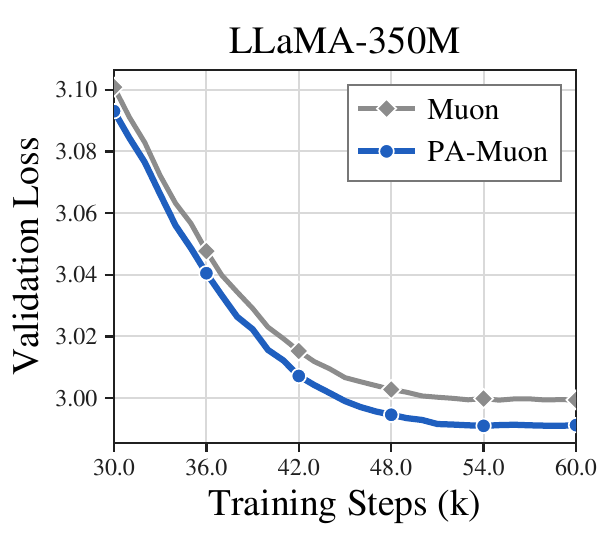}

    \caption{
        Training and evaluation curves for 130M and 350M LLaMA-style models
        optimized with AdamW and Muon using the standard PA correction.
        From left to right, the columns show AdamW training, AdamW evaluation,
        Muon training, and Muon evaluation; the top and bottom rows correspond
        to 130M and 350M models.
    }
    \label{fig:main_theta_results}

\end{figure*}

\begin{figure}[!t]
  \centering
  \begin{minipage}[t]{0.49\textwidth}
    \vspace{0pt}
    \centering
    \includegraphics[width=0.49\linewidth]
      {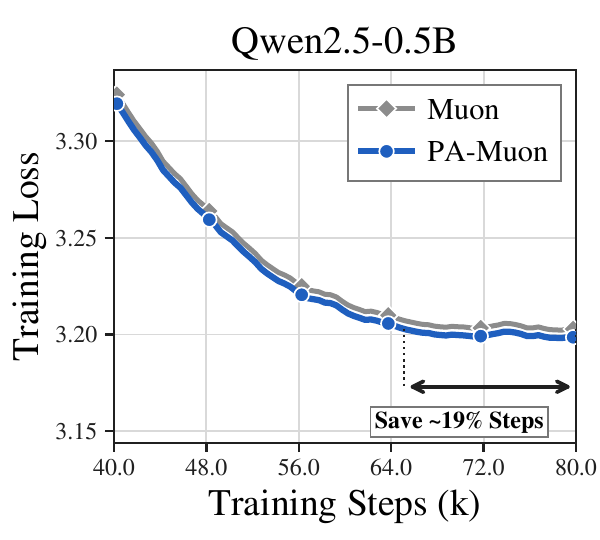}%
    \hfill
    \includegraphics[width=0.49\linewidth]
      {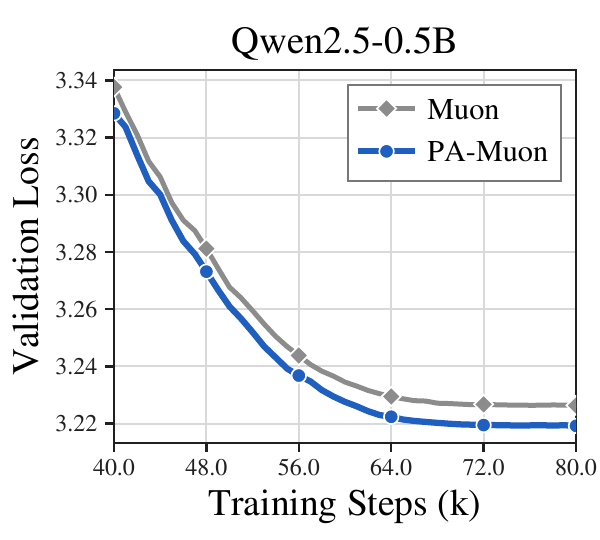}
    \caption{Qwen2.5-0.5B training (left) and evaluation (right) loss
      with Muon and PA-Muon.}
    \label{fig:qwen_pa_appendix}
    \label{fig:qwen_theta_results}
  \end{minipage}%
  \hfill
  \begin{minipage}[t]{0.49\textwidth}
    \vspace{0pt}
    \centering
    \captionsetup{type=table,justification=raggedright,singlelinecheck=false}
    \caption{\textbf{Training cost and wall-clock savings.} Per-step cost
      and estimated time saving to the same training loss.}
    \label{tab:training_cost}
    \paperTableSetup[2pt]
    \footnotesize
    \begin{tabular*}{\linewidth}{@{\extracolsep{\fill}}llr>{\columncolor{papertableblue}}rr>{\columncolor{papertableblue}}rr@{}}
      \toprule
      \paperHead{Model} & \paperHead{Optimizer}
        & \multicolumn{2}{c}{\paperHead{Step time (s)}}
        & \multicolumn{2}{c}{\paperHead{Memory (GiB)}}
        & \paperHead{Saving}\\
      \cmidrule(lr){3-4}\cmidrule(lr){5-6}
        & & \paperHead{Base} & \paperHead{PA}
        & \paperHead{Base} & \paperHead{PA} & \\
      \midrule
      \multirow{2}{*}{\shortstack[l]{\textbf{LLaMA}\\\textbf{130M}}} & AdamW
        & 0.760 & 0.806 & 30.83 & 30.83 & \textbf{7.7\%}\\
        & Muon & 0.820 & 0.840 & 30.83 & 30.83 & \textbf{20.1\%}\\
      \cmidrule(lr){1-7}
      \multirow{2}{*}{\shortstack[l]{\textbf{LLaMA}\\\textbf{350M}}} & AdamW
        & 0.629 & 0.657 & 32.65 & 32.65 & \textbf{23.8\%}\\
        & Muon & 0.663 & 0.668 & 31.66 & 31.66 & \textbf{22.4\%}\\
      \cmidrule(lr){1-7}
      \shortstack[l]{\textbf{Qwen2.5}\\\textbf{0.5B}} & Muon
        & 0.751 & 0.763 & 59.82 & 59.82 & \textbf{17.7\%}\\
      \bottomrule
    \end{tabular*}
    \paperTableNotes{PA uses the $\theta_i^2$ profile. Shaded columns report PA;
      memory denotes peak allocated GPU memory.}
  \end{minipage}
\end{figure}

\noindent\textbf{Models and training.}
We pretrain 130M- and 350M-parameter LLaMA-style models
\citep{touvron2023llama} and Qwen2.5-0.5B \citep{qwen2024qwen25} on C4
\citep{raffel2020t5}. The LLaMA-style models use multi-head attention,
whereas Qwen uses grouped-query attention and a different RoPE base.
All runs use sequence length 256, a global batch size of 256 sequences
(65,536 tokens per update), bfloat16 training, and a $10\%$ linear warmup
followed by cosine learning-rate decay. The LLaMA-style runs use NVIDIA
L40S GPUs (48 GB), and the Qwen runs use NVIDIA A800 GPUs (80 GB).
The three model sizes
are trained for 20,000, 60,000, and 80,000 updates, respectively, corresponding
to approximately 1.31B, 3.93B, and 5.24B training tokens. PA modifies only
RoPE-aligned Q/K cells; all remaining updates follow the base optimizer.
Full architectures, optimizer settings, and training details are given in
Appendix~\ref{app:experimental_setup}.

\noindent\textbf{Hyperparameter selection and evaluation.}
For each LLaMA model and optimizer, with or without PA, the long-run configuration
is selected by final validation loss in 10,000-update sweeps. These are
independently selected configurations, so the compared methods need not use
the same learning rate. For Qwen, a compact check selects the common
Muon-family learning-rate pair $(8,1.36)\times10^{-3}$ for the reported
comparisons. The candidate grids and selected settings are in
Appendix~\ref{app:hyperparameter_selection}. We track training loss and
periodic C4 validation loss; downstream evaluations are not used \mbox{for hyperparameter selection.}

\subsection{Pretraining Performance and Training Cost}
\label{sec:pretraining_convergence}

\noindent\textbf{Standard PA on LLaMA-style models.}
Figure~\ref{fig:main_theta_results} compares standard PA with its
corresponding base optimizer. Across the two model sizes and AdamW/Muon,
PA reaches the corresponding baseline training-loss level with approximately
$13\%$--$27\%$ \mbox{fewer optimizer updates.} The validation curves show the same
overall improvement.

%
%
%
\noindent\textbf{Transfer to Qwen2.5-0.5B.}
Figure~\ref{fig:qwen_pa_appendix} compares Muon with PA-Muon on Qwen.
PA reaches the corresponding baseline training loss with approximately
$19\%$ fewer updates. Validation loss exhibits the same overall trend.
These results extend the comparison to Qwen's grouped-query attention
and different RoPE base.

\noindent\textbf{Training cost.}
Table~\ref{tab:training_cost} reports the measured per-step costs of standard
PA. Its runtime overhead is approximately $0.8\%$--$6.1\%$, with no
measurable increase in peak allocated GPU memory. Combining these measured
step times with the corresponding step reductions gives an estimated
wall-clock saving of $7.7\%$--$23.8\%$ to reach the same training loss.

\subsection{Ablation Studies}
\label{sec:main_ablations}

Unless otherwise specified, all ablations use the 130M LLaMA-style model
on C4, sequence length 256, training seed 42, evaluation seed 12{,}345,
peak learning rate $1.5\times10^{-3}$, and 10,000 optimizer updates.
We keep the learning-rate schedule and remaining settings fixed across
variants and report the final validation loss. This fixed-rate protocol
differs from the independently selected learning rates and evaluation seed
42 used in Table~\ref{tab:theta_hparam_sweep}, so its AdamW endpoint refers
to a different configuration. Each ablation isolates a component of PA.
\begin{table}[t]
  \centering
  \captionsetup{justification=raggedright,singlelinecheck=false}
  \caption{\textbf{Finite update map and positional sensitivity.} Validation loss under a common training configuration.}
  \label{tab:ablations}
  \paperTableSetup[5pt]
  \begin{tabularx}{\linewidth}{>{\raggedright\arraybackslash}X>{\centering\arraybackslash}Xrr}
    \toprule
    \paperHead{Variant} & \paperHead{Angular multiplier $p_i$}
      & \paperHead{Val. loss $\downarrow$} & \paperHead{$\Delta_{\mathrm{AdamW}}$}\\
    \midrule
AdamW (Cartesian)
        & ---
        & 3.42035
        & --- \\

        Polar update only
        & $1$
        & 3.41352
        & -0.00683 \\

        \addlinespace[3pt]

        \rowcolor{papertableblue}
        \textbf{Exact, eight offsets}
        & $(1+\kappa S_i^{\mathrm E})^{-1}$
        & 3.38649
        & -0.03386 \\

        \rowcolor{papertableblue}
        \textbf{Exact, causal pairs}
        & $(1+\kappa S_i^{\mathrm C})^{-1}$
        & \textbf{3.38472}
        & \textbf{-0.03563} \\

        \rowcolor{papertableblue}
        \textbf{Standard PA} ($\theta_i^2$)
        & $(1+\kappa \theta_i^2)^{-1}$
        & 3.38857
        & -0.03178 \\
    \bottomrule
  \end{tabularx}
  \paperTableNotes{The polar-only control retains the finite PA update map but removes frequency-dependent angular attenuation. The exact variants use displacement-dependent sensitivities; standard PA uses the low-frequency $\theta_i^2$ profile. Negative $\Delta_{\mathrm{AdamW}}$ indicates improvement over AdamW; $\kappa=35$. Shaded rows denote PA variants.}
\end{table}

\begin{table}[t]
  \centering
  \captionsetup{justification=raggedright,singlelinecheck=false}
  \caption{\textbf{Frequency and cell alignment controls.} Assignment of angular attenuation to RoPE frequencies and cells.}
  \label{tab:ablation_alignment}
  \paperTableSetup[5pt]
  \begin{tabularx}{\linewidth}{>{\raggedright\arraybackslash}X>{\raggedright\arraybackslash}Xlrr}
    \toprule
    \paperHead{Variant} & \paperHead{Cell pairing} & \paperHead{Multiplier}
      & \paperHead{Val. loss $\downarrow$} & \paperHead{$\Delta_{\mathrm{aligned}}$}\\
    \midrule
\rowcolor{papertableblue}
        \textbf{RoPE-aligned (reference)}
        & RoPE
        & $p_i^{\mathrm{LF}}$
        & \textbf{3.38857}
        & $0$ \\

        Reversed assignment
        & RoPE
        & $p_{N+1-i}^{\mathrm{LF}}$
        & 3.40498
        & +0.01641 \\

        Shuffled assignment
        & RoPE
        & $p_{\sigma(i)}^{\mathrm{LF}}$
        & 3.39997
        & +0.01140 \\

        Mean-matched constant
        & RoPE
        & $\bar p^{\mathrm{LF}}$
        & 3.39698
        & +0.00841 \\

        \addlinespace[3pt]

        Random row pairing
        & Random, within head
        & $p_i^{\mathrm{LF}}$
        & 3.39906
        & +0.01049 \\
    \bottomrule
  \end{tabularx}
  \paperTableNotes{The shaded RoPE-aligned reference uses $p_i^{\mathrm{LF}}=(1+35\theta_i^2)^{-1}$. The controls preserve or simplify this profile while disrupting its assignment to RoPE frequencies or its cell structure. Positive $\Delta_{\mathrm{aligned}}$ indicates higher validation loss than correctly aligned PA.}
\end{table}

\subsubsection{Finite update map and positional sensitivity}
We first separate the effect of PA's finite scale--rotation update from that
of its RoPE-dependent angular correction. The polar-only control uses the same
finite update map as PA but sets $p_i=1$ for every RoPE pair, thereby removing
all frequency-dependent angular attenuation.

We next compare standard PA's practical low-frequency profile with the exact
sensitivity to token displacement:
\begin{equation}
S_i(\pi)
=
\mathbb E_{h\sim\pi}
\left[
4\sin^2\left(\frac{h\theta_i}{2}\right)
\right],
\qquad
p_i^{\mathrm{ana}}
=
\left(1+\kappa S_i(\pi)\right)^{-1}.
\label{eq:ablation_exact_sensitivity}
\end{equation}
We consider two choices of the displacement distribution $\pi$. The first
uniformly weights eight representative offsets
$\{1,2,4,8,16,32,64,128\}$, while the second weights causal token-pair
displacements according to their frequency within a sequence of length 256.
We denote the corresponding sensitivities by $S_i^{\mathrm E}$ and
$S_i^{\mathrm C}$, respectively. These exact profiles are compared with the practical multiplier
$p_i^{\mathrm{LF}}=(1+\kappa\theta_i^2)^{-1}$ used by standard PA. As discussed in
Section~\ref{sec:practical_pa_gradient}, the latter follows from the low-frequency approximation
$S_i(\pi)\propto\theta_i^2$, with the common displacement-dependent \mbox{factor absorbed into $\kappa$.}

Table~\ref{tab:ablations} separates the effect of the finite update map from
that of the RoPE-dependent angular weighting. Replacing Cartesian addition
with the finite polar update alone yields only a modest improvement, reducing
the validation loss from $3.42035$ to $3.41352$. In contrast, incorporating
the exact positional sensitivity produces substantially larger gains under
both tested displacement distributions, reaching $3.38649$ with eight
representative offsets and $3.38472$ \mbox{with causal-pair weighting.}

The practical low-frequency profile used by standard PA achieves a validation
loss of $3.38857$, retaining most of the improvement obtained by the exact
profiles while avoiding the need to specify an explicit displacement
distribution. These results support the use of the $\theta_i^2$ profile as a
simple architecture-only surrogate for the exact positional sensitivity.

\begin{table}[!t]
  \centering
  \captionsetup{justification=raggedright,singlelinecheck=false}
  \caption{\textbf{Zero-shot downstream results on LLaMA-style models.} Accuracy (\%) of the final pretraining checkpoints.}
  \label{tab:main_downstream}
  \paperTableSetup[3.5pt]
  \begin{tabularx}{\linewidth}{l>{\raggedright\arraybackslash}X*{7}{r}@{\hspace{8pt}}r}
    \toprule
    \paperHead{Model} & \paperHead{Optimizer}
      & \paperHead{ARC-E} & \paperHead{Hella.} & \paperHead{PIQA}
      & \paperHead{SciQ} & \paperHead{WG} & \paperHead{SocialIQA}
      & \paperHead{WSC273} & \paperHead{Avg.}\\
    \midrule
    \multirow{4}{*}{\textbf{130M}} & AdamW
      & \textbf{36.32} & 28.82 & 60.88 & \textbf{65.70} & 50.75 & 35.06 & 54.95 & 47.50\\
      & \cellcolor{papertableblue}\textbf{PA-AdamW}
      & \cellcolor{papertableblue}35.82 & \cellcolor{papertableblue}\textbf{29.24} & \cellcolor{papertableblue}\textbf{61.37} & \cellcolor{papertableblue}64.50 & \cellcolor{papertableblue}\textbf{51.62} & \cellcolor{papertableblue}\textbf{35.77} & \cellcolor{papertableblue}\textbf{58.61} & \cellcolor{papertableblue}\textbf{48.13}\\
    \cmidrule(lr){2-10}
     & Muon
      & 37.37 & 28.76 & 61.64 & 65.90 & 51.07 & 33.67 & 54.21 & 47.52\\
      & \cellcolor{papertableblue}\textbf{PA-Muon}
      & \cellcolor{papertableblue}\textbf{38.17} & \cellcolor{papertableblue}\textbf{29.51} & \cellcolor{papertableblue}\textbf{61.97} & \cellcolor{papertableblue}\textbf{67.50} & \cellcolor{papertableblue}\textbf{51.46} & \cellcolor{papertableblue}\textbf{34.24} & \cellcolor{papertableblue}\textbf{57.51} & \cellcolor{papertableblue}\textbf{48.62}\\
    \midrule
    \multirow{4}{*}{\textbf{350M}} & AdamW
      & 38.64 & 32.68 & \textbf{65.13} & \textbf{70.40} & 50.75 & \textbf{34.60} & 57.51 & 49.96\\
      & \cellcolor{papertableblue}\textbf{PA-AdamW}
      & \cellcolor{papertableblue}\textbf{40.03} & \cellcolor{papertableblue}\textbf{33.39} & \cellcolor{papertableblue}64.09 & \cellcolor{papertableblue}68.80 & \cellcolor{papertableblue}\textbf{51.14} & \cellcolor{papertableblue}32.66 & \cellcolor{papertableblue}\textbf{60.07} & \cellcolor{papertableblue}\textbf{50.03}\\
    \cmidrule(lr){2-10}
     & Muon
      & 39.31 & 33.31 & 64.91 & 69.30 & 50.59 & \textbf{34.95} & 57.51 & 49.98\\
      & \cellcolor{papertableblue}\textbf{PA-Muon}
      & \cellcolor{papertableblue}\textbf{40.11} & \cellcolor{papertableblue}\textbf{33.82} & \cellcolor{papertableblue}\textbf{65.51} & \cellcolor{papertableblue}\textbf{70.60} & \cellcolor{papertableblue}\textbf{51.70} & \cellcolor{papertableblue}32.25 & \cellcolor{papertableblue}\textbf{60.44} & \cellcolor{papertableblue}\textbf{50.63}\\
    \bottomrule
  \end{tabularx}
  \paperTableNotes{Boldface marks the best score within each model and base-optimizer family; ties at the reported precision are boldfaced jointly. Shading denotes PA results. Avg. is the unweighted mean across the listed tasks. }
\end{table}

\begin{table}[!t]
  \centering
  \captionsetup{justification=raggedright,singlelinecheck=false}
  \caption{\textbf{Zero-shot downstream results on Qwen2.5-0.5B.} Accuracy (\%) of the final pretraining checkpoints.}
  \label{tab:qwen_downstream}
  \paperTableSetup[3pt]
  \begin{tabularx}{\linewidth}{>{\raggedright\arraybackslash}X*{10}{r}@{\hspace{8pt}}r}
    \toprule
    \paperHead{Optimizer} & \paperHead{ARC-C} & \paperHead{ARC-E}
      & \paperHead{Hella.} & \paperHead{MMLU} & \paperHead{OBQA}
      & \paperHead{PIQA} & \paperHead{SciQ} & \paperHead{WG}
      & \paperHead{SocialIQA} & \paperHead{WSC273} & \paperHead{Avg.}\\
    \midrule
    Muon
      & 24.06 & 38.68 & \textbf{34.71} & 22.96 & 26.00 & \textbf{66.00} & \textbf{69.20} & 51.62 & \textbf{33.54} & \textbf{55.68} & 42.25\\
    \rowcolor{papertableblue}
    \textbf{PA-Muon}
      & \textbf{24.23} & \textbf{39.98} & 34.48 & \textbf{23.00} & \textbf{27.60} & 65.94 & 68.50 & \textbf{51.70} & 33.23 & 54.95 & \textbf{42.36}\\
    \bottomrule
  \end{tabularx}
  \paperTableNotes{Boldface marks the best score in each column; the shaded row denotes PA. Avg. is the unweighted mean across the listed tasks. }
\end{table}

\subsubsection{Frequency and Cell Alignment}
\label{app:ablation_alignment}

We finally test whether PA benefits merely from attenuating angular updates,
or whether the attenuation must be aligned with the underlying RoPE structure.
Using the standard profile
$p_i^{\mathrm{LF}}=(1+35\theta_i^2)^{-1}$, we construct several controls that deliberately
break this alignment. Reversed and shuffled assignments apply the same set of
multipliers to incorrect RoPE pairs, while a mean-matched control replaces
the pair-dependent multipliers by their arithmetic mean. We also consider a
random row-pairing control that applies PA to randomly paired query/key
projection rows within each attention head rather than to the native
RoPE-aligned cells. In the table, $\sigma$ denotes the shuffled permutation,
and $\bar p^{\mathrm{LF}}$ is the arithmetic mean of the multipliers.

Correctly aligned PA achieves the lowest validation loss among all tested
controls. Reversing or shuffling the multiplier assignment degrades
performance despite preserving the same set of multiplier values, while
replacing the profile by its mean also performs worse than the
frequency-dependent assignment. Randomizing the row pairing produces a
similar degradation. Together, these results indicate that the benefit of PA
depends not only on generic angular attenuation, but also on aligning that
attenuation with the RoPE frequencies and their native parameter cells.
These controls do not explicitly match the realized update norm across
variants, and should therefore be interpreted as evidence for the importance
of RoPE alignment rather than as an identification of a unique optimization
mechanism.

The additional sensitivity checks in Appendix~\ref{app:ablation_strength}
show a broad near-best region for the PA strength in the tested
single-seed setting. The complete strength comparison remains in the appendix.

\subsection{Downstream Evaluation}
\label{sec:main_downstream}

We evaluate the final pretraining checkpoints after 20,000 updates for the
130M models, 60,000 updates for the 350M models, and 80,000 updates for
Qwen2.5-0.5B in a zero-shot setting,
comparing each base optimizer with its PA counterpart. Tables~\ref{tab:main_downstream}
and~\ref{tab:qwen_downstream} report the individual task scores and their
unweighted averages.

ARC-E~\citep{clark2018arc}, HellaSwag~\citep{zellers2019hellaswag}, and
PIQA~\citep{bisk2020piqa} use normalized accuracy, while
SciQ~\citep{welbl2017sciq}, WinoGrande~\citep{sakaguchi2021winogrande},
SocialIQA~\citep{sap2019socialiqa}, and
WSC273~\citep{levesque2012winograd} use accuracy. The reported average is
the unweighted mean across the task scores. The Qwen2.5-0.5B evaluation
extends this benchmark set with ARC-C~\citep{clark2018arc},
MMLU~\citep{hendrycks2020measuring}, and OpenBookQA
(OBQA)~\citep{mihaylov2018can}. Downstream scores are not used for
hyperparameter tuning.

%
%
%
%
Table~\ref{tab:main_downstream} reports the LLaMA-style results. Across both
model scales and base optimizers, PA improves the average downstream score
over the corresponding baseline. The gains are not uniform across individual
tasks, suggesting that PA preserves and, in aggregate, modestly improves
downstream transfer quality \mbox{while accelerating pretraining.}

For Qwen2.5-0.5B, Table~\ref{tab:qwen_downstream} compares the checkpoints
trained with Muon and PA-Muon. PA maintains comparable performance across
individual tasks while modestly improving the aggregate average from
$42.25$ to $42.36$. Together with the pretraining results in
Section~\ref{sec:pretraining_convergence}, these results indicate that faster
Qwen pretraining does not come at an evident loss of downstream quality.

\FloatBarrier
\section{Conclusion}
\label{sec:conclusion}
\label{sec:main_end}

We identify a RoPE-induced positional-step mismatch: equal parameter-space
turns can produce unequal changes in positional behavior across RoPE pairs.
The analytic sensitivity quantifies this mismatch and exposes the same
rotary factor in attention-score derivatives and a loss-weighted response
bound. Motivated by this structure, Position-Aware Preconditioning preserves
the base optimizer's scale component while recalibrating its turn using
known RoPE information. PA wraps existing optimizers without an additional
forward/backward pass or persistent per-parameter state, and its ideal
gradient specialization retains a standard first-order stationarity guarantee.

Across LLaMA-style and Qwen pretraining, PA reaches the reported baseline
loss targets sooner with modest per-step overhead and no measurable increase
in peak allocated memory. The ablations support the importance of matching
the correction to RoPE frequencies and their native parameter cells, while
the task-wise downstream results show that faster pretraining preserves and,
in aggregate, modestly improves transfer quality. These results support using
architecture-known positional structure alongside the statistical and matrix
structure already exploited by base optimizers.

	\bibliographystyle{abbrvnat}
	\begingroup
	\renewcommand{\bibfont}{\normalfont}
	\bibliography{references}
	\endgroup

	\newpage
	\appendix
	\numberwithin{equation}{section}

\section{Positional Response and Local Optimization Models}
\label{app:sensitivity_proofs}

\subsection{Exact response change and the meaning of the coordinates}
\label{app:a1}
Before analyzing the positional response induced by a RoPE-aligned parameter
cell, we first justify the local scale--turn parameterization used throughout
the paper. The purpose of this construction is to connect an arbitrary
Cartesian perturbation of a two-dimensional parameter cell to two geometrically
meaningful local coordinates: a radial change in magnitude and an angular turn
in direction. We then realize these local coordinates through the finite map
$\mathbf w(s,\phi)=(1+s)\mathbf R(\phi)\mathbf w$. The following proposition
shows that every infinitesimal cell perturbation admits a unique radial--angular
decomposition and that the finite scale--turn map reproduces this perturbation
to first order.

\begin{proposition}[Local scale--turn coordinates and finite realization]
	\label{prop:local_scale_turn_coordinates}
	For any nonzero cell $\mathbf w\in\mathbb R^2$, let
	$r=\|\mathbf w\|_2$,
	$\mathbf e_r=\mathbf w/r$, and
	$\mathbf e_\phi=\mathbf J\mathbf e_r$, where
	$\mathbf J=
	\left[\begin{smallmatrix}
		0 & -1\\
		1 & 0
	\end{smallmatrix}\right]$.
	Then $\{\mathbf e_r,\mathbf e_\phi\}$ is an orthonormal basis of
	$\mathbb R^2$. Consequently, any perturbation
	$\boldsymbol\xi\in\mathbb R^2$ admits the unique representation
	$\boldsymbol\xi=r(s\mathbf e_r+\phi\mathbf e_\phi)$, where
	$s=\langle\boldsymbol\xi,\mathbf e_r\rangle/r$ and
	$\phi=\langle\boldsymbol\xi,\mathbf e_\phi\rangle/r$.

	Moreover, the finite scale--turn map
	$\mathbf w(s,\phi)=(1+s)\mathbf R(\phi)\mathbf w$ satisfies, for sufficiently
	small $s$ and $\phi$,
	\begin{equation}
		\mathbf w(s,\phi)
		=
		\mathbf w+\boldsymbol\xi
		+
		\mathcal O\!\left(
		r\bigl(|s\phi|+\phi^2\bigr)
		\right).
		\label{eq:appendix_finite_expansion}
	\end{equation}
	Hence, its first-order increment coincides with
	$\boldsymbol\xi$.
\end{proposition}

\begin{proof}
	Since $\mathbf J^{\top}\mathbf J=\mathbf I$ and
	$\mathbf e_r^{\top}\mathbf J\mathbf e_r=0$,
	$\mathbf e_\phi=\mathbf J\mathbf e_r$ is a unit vector orthogonal to
	$\mathbf e_r$. Therefore,
	$\{\mathbf e_r,\mathbf e_\phi\}$ forms an orthonormal basis of
	$\mathbb R^2$. Every $\boldsymbol\xi\in\mathbb R^2$ therefore decomposes
	uniquely as
	$\boldsymbol\xi
	=
	\langle\boldsymbol\xi,\mathbf e_r\rangle\mathbf e_r
	+
	\langle\boldsymbol\xi,\mathbf e_\phi\rangle\mathbf e_\phi
	=
	r(s\mathbf e_r+\phi\mathbf e_\phi)$.

	Expanding $\mathbf R(\phi)=\mathbf I+\phi\mathbf J+\mathcal O(\phi^2)$
	in $(1+s)\mathbf R(\phi)\mathbf w$ gives linear terms
	$sr\mathbf e_r+\phi r\mathbf e_\phi=\boldsymbol\xi$ and remainder
	$\mathcal O(r(|s\phi|+\phi^2))$ for bounded small $s,\phi$.
	This proves Eq.~\eqref{eq:appendix_finite_expansion}.
\end{proof}

Equation~\eqref{eq:appendix_finite_expansion} shows that the
scale--turn map is a finite realization of the local tangent perturbation
rather than an additional modeling assumption. The remainder term arises only
from the nonlinear finite rotation and therefore does not omit any
first-order component of the original Cartesian perturbation.

We next prove Proposition~\ref{prop:frequency_positional_sensitivity}.
By Proposition~\ref{prop:local_scale_turn_coordinates}, $s$ and $\phi$
represent the local radial and angular components of a cell perturbation.
Because the positional response is normalized by the cell magnitude, the
positive radial factor $1+s$ cancels exactly. Hence, the proof reduces to
quantifying how the angular turn $\phi$ interacts with the rotary transformation
$\mathbf R(h\theta_i)$.

\begin{proof}[Proof of Proposition~\ref{prop:frequency_positional_sensitivity}]
	For $s>-1$, normalization removes the positive scale:
	\[
	\frac{(1+s)\mathbf R(\phi)\mathbf w}
	{\|(1+s)\mathbf R(\phi)\mathbf w\|_2}
	=\mathbf R(\phi)\mathbf e_r.
	\]
	Therefore the response difference is
	\[
	\boldsymbol\psi_{i,h}(\mathbf w(s,\phi))-
	\boldsymbol\psi_{i,h}(\mathbf w)
	=(\mathbf R(h\theta_i)-\mathbf I)(\mathbf R(\phi)-\mathbf I)\mathbf e_r.
	\]
	For every real $\alpha$,
	\begin{equation}
		(\mathbf R(\alpha)-\mathbf I)^\top(\mathbf R(\alpha)-\mathbf I)
		=4\sin^2(\alpha/2)\mathbf I.
		\label{eq:rotation_difference_identity}
	\end{equation}
	Applying this identity twice and using $\|\mathbf e_r\|_2=1$ gives
	\[
	\|\boldsymbol\psi_{i,h}(\mathbf w(s,\phi))-
	\boldsymbol\psi_{i,h}(\mathbf w)\|_2^2
	=16\sin^2(h\theta_i/2)\sin^2(\phi/2).
	\]
	Taking the expectation over $h$ gives
	$D_i(\phi)=4S_i\sin^2(\phi/2)$, the exact identity in
	Eq.~\eqref{eq:exact_positional_drift}. Since
	$4\sin^2(\phi/2)=\phi^2+\mathcal O(\phi^4)$, its small-turn expansion is
	$S_i\phi^2+\mathcal O(S_i\phi^4)$. In particular, a pure positive rescaling
	leaves the normalized response unchanged. A negative rescaling is not covered:
	it reverses the direction, which is why $s>-1$ is required.
\end{proof}

The result is about a \emph{vector-valued normalized response}. It does not
say that the response norm changes with orientation, nor that every attention
score changes when two cells turn together. The response vector can rotate
while its norm stays fixed; query/key interactions can also cancel such turns.

\subsection{From a response change to an effective positional learning rate}
\label{app:response_lr}

This subsection defines the effective positional learning rate used in
Section~\ref{sec:pa_step_size}. It concerns the local response model, not the
entire attention-to-loss map. Fix a nonzero cell $\mathbf w$ of pair $i$ and
the displacement distribution $\pi$. Stack the normalized responses as
\[
\boldsymbol\Psi_i(\phi)
:=\operatorname{col}_{h}\!\bigl(
\sqrt{\pi(h)}\,\boldsymbol\psi_{i,h}(\mathbf R(\phi)\mathbf w)
\bigr),
\qquad
\mathbf b_i:=
\left.\frac{\partial\boldsymbol\Psi_i}{\partial\phi}\right|_{\phi=0}.
\]
Here $\mathbf b_i$ is the first-order change of the stacked response per unit
turn, and $\phi=0$ denotes no additional turn \mbox{at the current cell.}

\begin{lemma}[Local response Jacobian scale]
	\label{lem:response_jacobian_scale}
	The response derivative satisfies
	\begin{equation}
		\|\mathbf b_i\|_2^2=S_i.
		\label{eq:response_jacobian_scale}
	\end{equation}
\end{lemma}
\begin{proof}
	The distance-$h$ block of $\mathbf b_i$ is
	$\sqrt{\pi(h)}(\mathbf R(h\theta_i)-\mathbf I)\mathbf J\mathbf e_r$.
	Since $\|\mathbf J\mathbf e_r\|_2=1$, the rotation identity in
	Eq.~\eqref{eq:rotation_difference_identity} gives its squared norm as
	$\pi(h)4\sin^2(h\theta_i/2)$. Summing over $h$ yields $S_i$.
\end{proof}

For $S_i>0$, let $\mathbf t_i=\mathbf b_i/\sqrt{S_i}$ be the unit response
direction reached by turning this cell. With $z_i=\sqrt{S_i}\phi_i$,
\[
\boldsymbol\Psi_i(\phi_i)
=\boldsymbol\Psi_i(0)+\mathbf t_i z_i+\mathcal O(\phi_i^2).
\]
Thus $z_i$ measures signed movement along the \emph{linearized} response
direction. For a differentiable loss $\ell$ on this response, define
$\ell_i^{\mathrm{loc}}(z)
:=\ell(\boldsymbol\Psi_i(0)+\mathbf t_i z)$.
No quadratic-loss assumption is needed for the following local update.

\begin{corollary}[Local effective turn-coordinate step]
	\label{cor:response_effective_step}
	Fix $p_i\in(0,1]$. A turn-coordinate gradient proposal with rate
	$\eta_\phi>0$, followed by turn scaling by $p_i$, gives
	\begin{equation}
		\Delta\phi_i
		=-\eta_\phi p_i
		\left.\frac{d\,\ell(\boldsymbol\Psi_i(\phi))}{d\phi}\right|_0,
		\qquad
		\Delta z_i
		=-\underbrace{\eta_\phi p_iS_i}_{\eta_i^{\mathrm{pos}}}
		(\ell_i^{\mathrm{loc}})'(0).
		\label{eq:local_positional_gradient_update}
	\end{equation}
	The second equality is exact for the linearized coordinate; the actual
	response change has an $\mathcal O((\Delta\phi_i)^2)$ remainder.
	For $S_i=0$, the first-order normalized response is zero and we set
	$\eta_i^{\mathrm{pos}}=0$ without defining $\mathbf t_i$.
\end{corollary}
\begin{proof}
	At the current response, the chain rule gives
	\[
	\left.\frac{d\,\ell(\boldsymbol\Psi_i(\phi))}{d\phi}\right|_0
	=\mathbf b_i^\top\nabla_{\boldsymbol\Psi}\ell
	=\sqrt{S_i}\,(\ell_i^{\mathrm{loc}})'(0).
	\]
	Multiply the turn update by $\sqrt{S_i}$ to obtain
	Eq.~\eqref{eq:local_positional_gradient_update}. Equivalently,
	\[
	\Delta\boldsymbol\Psi_i
	=-\eta_\phi p_i\mathbf b_i\mathbf b_i^\top
	\nabla_{\boldsymbol\Psi}\ell
	+\mathcal O((\Delta\phi_i)^2).
	\]
	For $S_i>0$, $\mathbf b_i\mathbf b_i^\top=S_i\mathbf t_i\mathbf t_i^\top$,
	so its only nonzero eigenvalue is $S_i$; for $S_i=0$, it is the zero operator.
	This proves both the effective-rate interpretation and the degenerate case.
\end{proof}

\noindent\textbf{Cartesian rates and cell norms.}
For a scalar cell loss and a Cartesian gradient proposal
$\Delta\mathbf w=-\eta\nabla_{\mathbf w}\ell$, the \mbox{extracted turn is}
\begin{equation}
	\Delta\phi^{\mathrm{base}}
	=\frac{\langle\Delta\mathbf w,\mathbf e_\phi\rangle}{r}
	=-\frac{\eta}{r^2}\frac{\partial\ell}{\partial\phi},
	\qquad \eta_\phi=\frac{\eta}{r^2}.
	\label{eq:cartesian_to_turn_rate}
\end{equation}
Indeed, $\partial\ell/\partial\phi
=r\langle\nabla_{\mathbf w}\ell,\mathbf e_\phi\rangle$.
PA multiplies this local turn by $p_i$. Consequently, for the normalized
response model its effective rate is $(\eta/r^2)p_iS_i$.
A shared Cartesian rate need not give a shared $\eta_\phi$; different cell
norms can introduce variation beyond the rotary factor. These coordinates
refer to the local proposal, not the exact angle of an additive endpoint.
A general adaptive proposal need not be a scalar multiple of the local loss
gradient, so the corollary is not an unconditional effective-rate formula for
AdamW or Muon on the full task loss.

\noindent\textbf{The corresponding Cartesian response metric.}
Write the stacked normalized response as a function of the cell,
$\boldsymbol\Psi_i(\mathbf w):=\operatorname{col}_{h}
(\sqrt{\pi(h)}\,\boldsymbol\psi_{i,h}(\mathbf w))$, and let
$\mathbf A_i=\partial\boldsymbol\Psi_i(\mathbf w)/\partial\mathbf w$.
Normalization removes the radial derivative, while a Cartesian increment
$\boldsymbol\xi$ has local turn
$\langle\boldsymbol\xi,\mathbf e_\phi\rangle/r$.
Hence $\mathbf A_i=\mathbf b_i\mathbf e_\phi^\top/r$, and
\begin{equation}
	\mathbf A_i^\top\mathbf A_i
	=\frac{S_i}{r^2}\mathbf e_\phi\mathbf e_\phi^\top,
	\qquad
	\|\mathbf A_i\boldsymbol\xi\|_2^2
	=\frac{S_i}{r^2}\langle\boldsymbol\xi,\mathbf e_\phi\rangle^2.
	\label{eq:cartesian_response_metric}
\end{equation}
The factor $r^{-2}$ distinguishes equal Cartesian displacements from equal
turns. The scale-balanced step cost in Appendix~\ref{app:local_loss_model}
normalizes both fidelity and penalty by the same radius.

\noindent\textbf{Relation to the illustrative quadratic loss.}
For the illustration in Section~\ref{sec:positional_sensitivity}, let
$z_i^\star=\sqrt{S_i}\phi_i^\star$ and consider
$\ell_i(\phi_i)=\frac{a}{2}(z_i-z_i^\star)^2
=\frac{aS_i}{2}(\phi_i-\phi_i^\star)^2$ with $a>0$.
Thus, $\partial^2\ell_i/\partial z_i^2=a$, while
$\partial^2\ell_i/\partial\phi_i^2=aS_i$.
The local linear response \mbox{model then gives}
\[
z_i^{t+1}-z_i^\star
=(1-a\eta_i^{\mathrm{pos}})(z_i^t-z_i^\star).
\]
Thus the effective rate multiplies curvature in the usual gradient-descent
error recurrence. Without PA, contraction across the $S_i>0$ directions
requires $0<\eta_\phi<2/(aS_{\max})$, where $S_{\max}=\max_i S_i>0$.
With PA, replace $S_i$ by $p_iS_i$. This is an illustration in the stated
quadratic model, not a claim that the full Transformer objective has that form.

\subsection{Equivalent local models and the finite PA correction}
\label{app:local_loss_model}

This subsection connects the quadratic step model in Section~\ref{sec:pa_minimal_correction}
to the original minimal-change correction. The different coordinates describe
the same local operator; the finite endpoint is specified separately.
Throughout, the nonzero cell $\mathbf w$, its radius $r$, the orthonormal
basis $\mathbf e_r,\mathbf e_\phi$, and the sensitivity $S_i$ are fixed.

\subsubsection{Cartesian, normalized, and scale--turn formulations}
\label{app:pa_equivalent_models}

For any signed base increment $\boldsymbol\Delta^{\mathrm{base}}$, use
Eq.~\eqref{eq:pa_cartesian_proximal} in
Section~\ref{sec:pa_minimal_correction}.
Its Hessian is $\mathbf I+\kappa S_i\mathbf e_\phi\mathbf e_\phi^\top\succ0$.
The first-order condition therefore gives the unique solution
$\boldsymbol\xi^\star=\mathbf P_i\boldsymbol\Delta^{\mathrm{base}}$,
where $\mathbf P_i$ has multiplier $p_i^{\mathrm{ana}}$ in
Eq.~\eqref{eq:pa_local_preconditioner}.

To recover the normalized-vector form, write
$\mathbf d=\boldsymbol\xi/r$ and
$\mathbf d^{\mathrm{base}}=\boldsymbol\Delta^{\mathrm{base}}/r$.
Dividing Eq.~\eqref{eq:pa_cartesian_proximal}'s objective by $r^2$ gives
\begin{equation}
	\min_{\mathbf d}\left\{
	\tfrac12\|\mathbf d-\mathbf d^{\mathrm{base}}\|_2^2
	+\tfrac\kappa2 S_i\|
	(\mathbf I-\mathbf e_r\mathbf e_r^\top)\mathbf d\|_2^2\right\}.
	\label{eq:rope_local_proximal}
\end{equation}
Next set $\mathbf d=s\mathbf e_r+\phi\mathbf e_\phi$ and
$\mathbf d^{\mathrm{base}}=s_A\mathbf e_r+\phi_A\mathbf e_\phi$.
Orthonormality turns this into
\begin{equation}
	\min_{s,\phi}\left\{
	\tfrac12(s-s_A)^2+\tfrac12(\phi-\phi_A)^2
	+\tfrac\kappa2 S_i\phi^2\right\},
	\qquad
	s^\star=s_A,\quad\phi^\star=p_i^{\mathrm{ana}}\phi_A.
	\label{eq:pa_local_proximal}
\end{equation}
Thus, all three formulations preserve the scale coordinate and attenuate the
turn by the same amount. In relative coordinates, $S_i\phi^2$ is the leading
squared normalized-response change. In Cartesian coordinates this quantity is
$S_i\langle\boldsymbol\xi,\mathbf e_\phi\rangle^2/r^2$;
Eq.~\eqref{eq:pa_cartesian_proximal} removes the same factor $r^{-2}$ from
both fidelity and penalty terms. It is not a literal unnormalized response
metric; compare Eq.~\eqref{eq:cartesian_response_metric}.

For a raw gradient proposal $\boldsymbol\Delta^{\mathrm{base}}=-\eta\mathbf g$,
completing the square gives
\[
\eta m_i(\boldsymbol\xi)
=\tfrac12\|\boldsymbol\xi+\eta\mathbf g\|_2^2
+\tfrac\kappa2 S_i\langle\boldsymbol\xi,\mathbf e_\phi\rangle^2
-\tfrac{\eta^2}{2}\|\mathbf g\|_2^2.
\]
Hence Eq.~\eqref{eq:pa_quadratic_step_model} has exactly the same minimizer.
For completeness, the derivatives at zero of
$\widetilde f(s,\phi)=f((1+s)\mathbf R(\phi)\mathbf w)$, with other
parameters fixed, are $g_s=r\langle\mathbf g,\mathbf e_r\rangle$ and
$g_\phi=r\langle\mathbf g,\mathbf e_\phi\rangle$. With
$\eta_c=\eta/r^2$, the same step model becomes
\begin{equation}
	m_i\bigl(r(s\mathbf e_r+\phi\mathbf e_\phi)\bigr)
	=g_s s+g_\phi\phi
	+\frac{s^2+\phi^2+\kappa S_i\phi^2}{2\eta_c}.
	\label{eq:local_task_model}
\end{equation}
A shared Cartesian rate $\eta$ therefore need not give a shared coordinate
rate $\eta_c$. This derivation explains the chosen quadratic update cost;
it does not identify it with the task Hessian or prove a loss upper bound.
For a general base proposal, Eq.~\eqref{eq:pa_cartesian_proximal} remains
a minimal-change problem without assuming the proposal is a gradient.

\subsubsection{The local increment and its finite realization}
\label{app:pa_finite_realization}

For any fixed $0<p_i\leq1$, the extracted coordinates satisfy
$\boldsymbol\Delta^{\mathrm{base}}=r(s_A\mathbf e_r+\phi_A\mathbf e_\phi)$.
The corrected local increment is exactly
$r(s_A\mathbf e_r+p_i\phi_A\mathbf e_\phi)=\mathbf P_i\boldsymbol\Delta^{\mathrm{base}}$.
Expanding the finite map in Eq.~\eqref{eq:pa_base_local_coordinates} yields
\begin{equation}
	\widehat{\mathbf w}-\mathbf w-\mathbf P_i\boldsymbol\Delta^{\mathrm{base}}
	=\mathcal O\!\left(r\bigl(|s_Ap_i\phi_A|+p_i^2\phi_A^2\bigr)\right)
	=\mathcal O\!\left(\frac{\|\boldsymbol\Delta^{\mathrm{base}}\|_2^2}{r}\right).
	\label{eq:pa_finite_remainder}
\end{equation}
The estimate holds for small relative steps, uniformly over $0<p_i\leq1$.
Thus $p_i=1$ removes attenuation, but retains the second-order difference from
Cartesian addition. For example, $\mathbf w=(1,0)^\top$ and
$\boldsymbol\Delta^{\mathrm{base}}=(0,\epsilon)^\top$ give the endpoint
$(\cos\epsilon,\sin\epsilon)^\top$, not $(1,\epsilon)^\top$.
The unconstrained local problem chooses coordinates; their positive-scale
interpretation requires $s_A>-1$. The gradient theorem ensures a stricter
local scale margin, while implementation safeguards have \mbox{a separate scope.}

\subsubsection{Why analytic PA balances effective positional learning rates}
\label{app:pa_response_calibration}

We compare one cell from each pair at the same local turn-coordinate rate
$\eta_\phi>0$. This holds the non-RoPE scaling fixed and isolates the
imbalance induced by $S_i$. Taking $p_i=1$ or
$p_i=p_i^{\mathrm{ana}}$ in Corollary~\ref{cor:response_effective_step}
gives the two rates in Eq.~\eqref{eq:pa_effective_positional_factor}.
Their ratio comparison does not require
Assumption~\ref{ass:conditional_loss_bound}; that additional condition is
used only for the finite-update loss claim below.

\begin{proof}[Proof of Proposition~\ref{prop:pa_positional_rate_balance}]
	For $S_i\geq S_j>0$, canceling the common $\eta_\phi$ gives the middle
	identity in Eq.~\eqref{eq:pa_response_ratio_compression}. The function
	$F_\kappa(S)=S/(1+\kappa S)$ is increasing on $S\geq0$, since
	$F_\kappa'(S)=(1+\kappa S)^{-2}>0$. Hence the corrected ratio is at least
	one. Also $(1+\kappa S_j)/(1+\kappa S_i)\leq1$, with strict inequality
	when $\kappa>0$ and $S_i>S_j$. This proves the upper comparison.
	For equal sensitivities the ratio is one; for $\kappa=0$ PA leaves both
	rates unchanged. If $S_j=0$, both its rates are zero, so no ratio with that
	denominator is asserted.
\end{proof}

\noindent\textbf{When are the rates nearly equal?}
For $\kappa>0$ and $S_i>0$,
\begin{equation}
	\eta_{i,\mathrm{PA}}^{\mathrm{pos}}
	=\frac{\eta_\phi}{\kappa}
	\left(1-\frac{1}{1+\kappa S_i}\right).
	\label{eq:pa_rate_saturation}
\end{equation}
This gives a quantitative version of the common-scale interpretation.
For any $\tau>0$, consider a nonempty finite group of pairs with
$\kappa S_i\geq\tau$. Their rates satisfy
\begin{equation}
	\frac{\eta_\phi}{\kappa}\frac{\tau}{1+\tau}
	\leq\eta_{i,\mathrm{PA}}^{\mathrm{pos}}
	<\frac{\eta_\phi}{\kappa},
	\qquad
	\frac{\max_i\eta_{i,\mathrm{PA}}^{\mathrm{pos}}}
	{\min_i\eta_{i,\mathrm{PA}}^{\mathrm{pos}}}
	\leq1+\frac1\tau,
	\label{eq:pa_near_equal_rates}
\end{equation}
where the extrema are over that group. The first bounds follow directly from
Eq.~\eqref{eq:pa_rate_saturation}; dividing them gives the ratio bound.
For example, $\tau=10$ bounds the rate ratio by $1.1$.
For any fixed positive sensitivities, pairwise rate ratios approach one as
$\kappa\to\infty$, but every absolute rate tends to zero when $\eta_\phi$
is fixed. Rate balance alone therefore does not imply rapid progress.

\noindent\textbf{Prescribed turns are a different comparison.}
The effective rate describes a gradient-driven local response. For a fixed
base proposal with relative scale $s_A>-1$ and turn $\phi_A$, the finite
update gives the exact \mbox{normalized response change:}
\begin{equation}
	D_i(p_i\phi_A)
	=4S_i\sin^2(p_i\phi_A/2)
	=S_ip_i^2\phi_A^2+\mathcal O(S_ip_i^4\phi_A^4).
	\label{eq:pa_corrected_response_drift}
\end{equation}
This follows from Proposition~\ref{prop:frequency_positional_sensitivity}.
The squared movement of a prescribed turn contains $p_i^2$; the local
response-gradient rate contains $p_i$ because its coefficient already
includes both forward and backward response derivatives. These are different
quantities. The finite sine expression is periodic, so its attenuation
interpretation is local, not a monotonicity claim for arbitrary large turns.

\noindent\textbf{What the comparison does not assume.}
Equal $\eta_\phi$ is a comparison condition, not a change to the implemented
optimizer. For a cell with radius $r_c$, Cartesian gradient descent gives
$\eta_{\phi,c}=\eta/r_c^2$ by Eq.~\eqref{eq:cartesian_to_turn_rate}.
With unequal base coordinate rates, the corrected ratio also contains
$\eta_{\phi,i}/\eta_{\phi,j}$, so its distance from one need not shrink.
Arbitrary adaptive proposals and the full attention interaction introduce
further structure not described by the normalized-response calculation.

The ratio guarantee uses the analytic multiplier, not an arbitrary decreasing
frequency profile. The practical $\theta_i^2$ profile approximates it when
$S_i\approx\mu_2\theta_i^2$, $\mu_2=\mathbb E_\pi[h^2]$, and the strengths
are matched by $\kappa_{\mathrm{LF}}=\mu_2\kappa_{\mathrm{ana}}$
(Appendix~\ref{app:profile_details}). Outside this regime, no exact ratio
guarantee is asserted. The finite-update loss
analysis below nevertheless applies to any fixed multipliers in $(0,1]$
under its own explicit assumptions.

\subsection{Conditional step-size improvement for the finite update}
\label{app:conditional_conditioning}

The response-rate comparison in Section~\ref{sec:pa_step_size} isolates the
rotary factor. To connect it to a shared step size for the actual training
loss, we specify the finite update and an additional local upper-bound
assumption, then prove the conditional step-size result used in the main text.

Let $\mathcal C$ index all PA cells, including their layer, head, and Q/K
identifiers, and let $i(c)$ identify the sensitivity and multiplier used by
cell $c$. A full Cartesian increment $\boldsymbol\xi$ contains cell
increments $\boldsymbol\xi_c$ and a remaining block
$\boldsymbol\xi_{\mathrm{rest}}$. At the current parameters $\mathbf W$,
assume all PA cells have radii $r_c>0$ and extract
\[
s_c=\frac{\langle\boldsymbol\xi_c,\mathbf e_{r,c}\rangle}{r_c},
\qquad
\phi_c=\frac{\langle\boldsymbol\xi_c,\mathbf e_{\phi,c}\rangle}{r_c}.
\]
The finite realization of this increment is
\begin{equation}
	\begin{aligned}
		\bigl[\operatorname{Retr}_{\mathbf W}(\boldsymbol\xi)\bigr]_c
		&=(1+s_c)\mathbf R(\phi_c)\mathbf w_c,
		&&c\in\mathcal C,\quad s_c>-1,\\
		\bigl[\operatorname{Retr}_{\mathbf W}(\boldsymbol\xi)\bigr]_{\mathrm{rest}}
		&=\mathbf W_{\mathrm{rest}}+\boldsymbol\xi_{\mathrm{rest}}.
	\end{aligned}
	\label{eq:global_pa_finite_map}
\end{equation}
For selected fixed $p_i\in(0,1]$, let $\mathbf P_{\mathbf W}$ have cell
blocks $\mathbf e_{r,c}\mathbf e_{r,c}^{\top}
+p_{i(c)}\mathbf e_{\phi,c}\mathbf e_{\phi,c}^{\top}$ and the identity
elsewhere. Then
$\operatorname{Retr}_{\mathbf W}(-\eta\mathbf P_{\mathbf W}\nabla f(\mathbf W))$
is exactly the ideal gradient specialization of Algorithm~\ref{alg:pa_gradient},
without decoupled decay or additional safeguards. The turn multiplier is
applied through $\mathbf P_{\mathbf W}$ once; the finite map applies no
second copy of it.

\begin{assumption}[Local finite-map quadratic upper bound]
	\label{ass:conditional_loss_bound}
	At the current $\mathbf W$, there exist $L_0>0$, $\rho\geq0$, and a
	specified neighborhood of zero such that every admissible
	$\boldsymbol\xi$ in that neighborhood satisfies
	\begin{equation}
		\begin{aligned}
			f(\operatorname{Retr}_{\mathbf W}(\boldsymbol\xi))
			\leq{}&f(\mathbf W)+\langle\nabla f(\mathbf W),\boldsymbol\xi\rangle
			+\frac{L_0}{2}\|\boldsymbol\xi\|_2^2\\
			&+\frac{\rho}{2}\sum_{c\in\mathcal C}
			S_{i(c)}\langle\boldsymbol\xi_c,\mathbf e_{\phi,c}\rangle^2.
		\end{aligned}
		\label{eq:conditional_pullback_model}
	\end{equation}
	Here admissibility requires $s_c>-1$ for every cell.
\end{assumption}

The common background term has coefficient $L_0$; the turn direction of cell
$c$ has total coefficient $L_0+\rho S_{i(c)}$. These coefficients describe
an upper model, not exact Hessian eigenvalues. The condition covers the finite
map's nonlinear effect and is not implied by the isolated GGN bound alone.
Other responses, cell norms, cross terms, and non-GGN curvature can also
matter. The constant $\rho$ is not the downstream weight bound $\beta$.
Neither $L_0$ nor $\rho$ is needed to run \mbox{the practical algorithm.}

\begin{proposition}[Conditional step-size benefit]
	\label{prop:profile_conditioning}
	Under Assumption~\ref{ass:conditional_loss_bound}, fix $p_i\in(0,1]$ and set
	\begin{equation}
		L(p):=\max\{L_0,\max_i p_i(L_0+\rho S_i)\}.
		\label{eq:profile_conditioning_main}
	\end{equation}
	For the ideal gradient update without decoupled decay, write
	$\mathbf g=\nabla f(\mathbf W)$ and $\mathbf P=\mathbf P_{\mathbf W}$.
	Whenever $-\eta\mathbf P\mathbf g$ is admissible and lies in the assumed
	neighborhood,
	\begin{equation}
		f(\operatorname{Retr}_{\mathbf W}(-\eta\mathbf P\mathbf g))
		\leq f(\mathbf W)-\eta\bigl(1-\eta L(p)/2\bigr)
		\mathbf g^\top\mathbf P\mathbf g.
		\label{eq:general_profile_descent}
	\end{equation}
	In particular, $0<\eta\leq1/L(p)$ guarantees a decrease of at least
	$\eta\mathbf g^\top\mathbf P\mathbf g/2$.
	For $p_i=p_i^{\mathrm{ana}}$ and $\kappa=\rho/L_0$, $L(p)=L_0$;
	for $p_i=1$, $L(p)=L_0+\rho S_{\max}$, where $S_{\max}:=\max_i S_i$.
\end{proposition}

\begin{proof}
	Let $\mathbf H_0$ denote the quadratic matrix on the right-hand side of
	Eq.~\eqref{eq:conditional_pullback_model}. In the local orthonormal scale--turn
	basis, its coefficients are $L_0$ on scale and non-PA directions and
	$L_0+\rho S_{i(c)}$ on turns. The corresponding coefficients of $\mathbf P$
	are $1$ and $p_{i(c)}$. Thus $\mathbf P^{1/2}\mathbf H_0\mathbf P^{1/2}$
	has coefficients $L_0$ and $p_{i(c)}(L_0+\rho S_{i(c)})$; these are the
	preconditioned upper-model coefficients referred to in the main text.
	Equivalently, direction by direction,
	\[
	\mathbf P\mathbf H_0\mathbf P\preceq L(p)\mathbf P.
	\]
	Substituting $\boldsymbol\xi=-\eta\mathbf P\mathbf g$ in the assumed
	bound gives
	\[
	f(\operatorname{Retr}_{\mathbf W}(-\eta\mathbf P\mathbf g))
	\leq f(\mathbf W)-\eta\mathbf g^\top\mathbf P\mathbf g
	+\frac{\eta^2}{2}\mathbf g^\top\mathbf P\mathbf H_0\mathbf P\mathbf g,
	\]
	which proves Eq.~\eqref{eq:general_profile_descent}. For
	$\eta\leq1/L(p)$, $1-\eta L(p)/2\geq1/2$. Since $\mathbf P$ is positive
	definite, the stated decrease is strictly positive unless $\mathbf g=0$.
	The preconditioner is evaluated at the fixed current state, so its derivative
	is not needed for \mbox{this one-step bound.}

	For analytic PA, substituting $p_i^{\mathrm{ana}}$ gives
	\begin{equation}
		L_\kappa
		=\max\left\{L_0,\max_i\frac{L_0+\rho S_i}{1+\kappa S_i}\right\}.
		\label{eq:informal_conditioning}
	\end{equation}
	At $\kappa=\rho/L_0$, every turn-direction ratio equals $L_0$, as stated
	in Eq.~\eqref{eq:pa_matched_turn_curvature}. At $\kappa=0$, the maximum is
	$L_0+\rho S_{\max}$. This proves the comparison, including $\rho=0$ and
	zero-sensitivity directions.
\end{proof}

The equality at the matched strength removes frequency variation from the
\emph{preconditioned quadratic upper model}. It does not make all actual
loss curvatures equal, nor does it make the response-only rates
$\eta_\phi p_i^{\mathrm{ana}}S_i$ exactly equal. The two conclusions concern different
quantities: the rate-ratio result holds without the loss-bound assumption,
while the present proposition uses that additional assumption to guarantee
finite-step loss decrease.

For the practical profile, the same proposition uses
$L(p)=\max\{L_0,\max_i(L_0+\rho S_i)/(1+\kappa\theta_i^2)\}$,
which need not equal $L_0$. The comparison at $p_i=1$ uses the same finite
scale--rotation map, not Cartesian addition. A smaller $L(p)$ relaxes one
sufficient step-size restriction, but changes $\mathbf g^\top\mathbf P\mathbf g$
and does not remove the neighborhood requirement. It therefore does not,
by itself, prove faster convergence for an arbitrary base optimizer or
practical training run.

\section{The RoPE-Specific Attention Derivative and Its Scope}
	\label{app:loss_level_geometry}

	We fix the chosen head's input activations and all parameters except its Q/K
	projections. The first two subsections derive the attention response; the
	remaining subsections establish its loss weighting, include all Q/K
	perturbations, analyze cancellations, and establish sharpness with an explicit attention model.
	Every parameter cell used in scale--turn coordinates is nonzero. All score
	vectors and Jacobians use
	a fixed order of the unmasked interactions in $\mathcal I$.

	\subsection{From cell turns to the attention-score derivative}
	\label{app:rope_jacobian_construction}

	For interaction $(m,n)$, signed displacement $h=n-m$, and RoPE pair $i$,
\begin{equation}
    a_{mn}^{(i)}
    =\sum_{j,\ell}x_{m,j}x_{n,\ell}
    \mathbf w_{Q,i,j}^{\top}\mathbf R(h\theta_i)\mathbf w_{K,i,\ell}.
    \label{eq:appendix_pair_attention_score}
\end{equation}
Set $\mathbf R_{i,h}=\mathbf R(h\theta_i)$ and, to shorten the formulas,
$\mathbf e_{Q,j}=\mathbf e_{r,Q,i,j}$,
$\mathbf e_{K,\ell}=\mathbf e_{r,K,i,\ell}$,
$\mathbf e_{p,j}^{\perp}=\mathbf J\mathbf e_{p,j}$, and
$c_{mn,j\ell}=x_{m,j}x_{n,\ell}r_{Q,i,j}r_{K,i,\ell}$.
Let $\delta a_{mn}^{(i)}$ be the derivative of the score when each Q/K
cell is perturbed by $\varepsilon\boldsymbol\xi_{p,i,j}$, at
$\varepsilon=0$.

Section~\ref{sec:attention_changes} shows, through a single query-cell turn, how the
rotation-difference operator $\mathbf R(h\theta_i)-\mathbf I$ enters an
actual attention-score derivative. We now extend this calculation to all
query and key cells and give the complete decomposition of the resulting
score response.

Lemma~\ref{lem:score_rope_turns} in
Section~\ref{sec:attention_changes} states the complete decomposition of this
score response. We prove it below in the \mbox{expanded cell coordinates.}

Lemma~\ref{lem:score_rope_turns} identifies how RoPE changes an attention
score's response to parameter cell turns:
$\delta a_{\mathrm R,mn}^{(i)}$ compares the first-order score changes induced
by the same turns with and without relative rotation. In
Eq.~\eqref{eq:score_rope_turn_response}, the first sum collects query-cell
turns, and the second collects key-cell turns. When
$\mathbf R(h\theta_i)=\mathbf I$, this difference vanishes, although the total
score change need not: the remainder still contains scale changes and ordinary
turning effects. Crucially, the same operator
$\mathbf R(h\theta_i)-\mathbf I$ used in
Section~\ref{sec:positional_sensitivity} now appears in the derivative of an
actual attention score, with cell magnitudes and query-key interactions
retained.

\begin{proof}[Proof of Lemma~\ref{lem:score_rope_turns}]

		Differentiating the score gives
		\begin{equation}
			\delta a_{mn}^{(i)}
			=\sum_{j,\ell}x_{m,j}x_{n,\ell}
			\bigl[\boldsymbol\xi_{Q,i,j}^\top\mathbf R_{i,h}\mathbf w_{K,i,\ell}
			+\mathbf w_{Q,i,j}^\top\mathbf R_{i,h}\boldsymbol\xi_{K,i,\ell}\bigr].
			\label{eq:interaction_first_variation}
		\end{equation}

		Substituting $\mathbf w=r\mathbf e_r$ and
		$\boldsymbol\xi=r(s\mathbf e_r+\phi\mathbf e_\phi)$, and splitting
		$\mathbf R_{i,h}=\mathbf I+(\mathbf R_{i,h}-\mathbf I)$ only in the turn
		terms, gives \mbox{the expanded decomposition}
		\begin{equation}
			\delta a_{mn}^{(i)}
			=\delta a_{\mathrm{rem},mn}^{(i)}+\delta a_{\mathrm R,mn}^{(i)},
			\label{eq:interaction_rope_decomposition}
		\end{equation}
		The two contributions are defined by
		\begin{align}
			\delta a_{\mathrm{rem},mn}^{(i)}
			=\sum_{j,\ell}c_{mn,j\ell}\bigl[&
			(s_{Q,i,j}+s_{K,i,\ell})\mathbf e_{Q,j}^\top
			\mathbf R_{i,h}\mathbf e_{K,\ell}\nonumber\\
			&+\phi_{Q,i,j}(\mathbf e_{Q,j}^{\perp})^\top\mathbf e_{K,\ell}
			+\phi_{K,i,\ell}\mathbf e_{Q,j}^\top\mathbf e_{K,\ell}^{\perp}\bigr],
			\label{eq:interaction_residual_variation}\\
			\delta a_{\mathrm R,mn}^{(i)}
			=\sum_{j,\ell}c_{mn,j\ell}\bigl[&
			\phi_{Q,i,j}(\mathbf e_{Q,j}^{\perp})^\top
			(\mathbf R_{i,h}-\mathbf I)\mathbf e_{K,\ell}\nonumber\\
			&+\phi_{K,i,\ell}\mathbf e_{Q,j}^\top
			(\mathbf R_{i,h}-\mathbf I)\mathbf e_{K,\ell}^{\perp}\bigr].
			\label{eq:interaction_rope_angular_variation}
		\end{align}
		In particular, $\delta a_{\mathrm R,mn}^{(i)}=0$ when $\mathbf R_{i,h}=\mathbf I$.

		The scale terms keep $\mathbf R_{i,h}$, while the identity-turn terms enter
		the remainder. Finally, use
		$r_{p,i,j}\mathbf e_{\phi,p,i,j}=\mathbf J\mathbf w_{p,i,j}$ and sum the
		unchanged opposite-side cells back into $\mathbf k_n^{(i)}$ or
		$\mathbf q_m^{(i)}$. This gives Eq.~\eqref{eq:score_rope_turn_response}.
		No first-order term is omitted; products of query and key perturbations are
		second order. The remainder is not a RoPE-free score derivative.
	\end{proof}

	\subsection{Matrix entries and proof of rotary weighting}
	\label{app:rope_frequency_curvature}

	This subsection expands the coefficient construction used in
	Lemma~\ref{lem:bandwise_frequency_factorization}. Retain the fixed order of
	interactions in $\mathcal I$, and let
	$\mathcal I_h=\{(m,n)\in\mathcal I:n-m=h\}$ and $n_h=|\mathcal I_h|$.
	The row submatrix $\mathbf J_{\mathrm R,i,h}$ keeps exactly these interactions,
	without changing the column order: query-cell turns first, followed by
	key-cell turns, as in $\boldsymbol\phi_i$.

\noindent\textbf{Interpreting the matrix entries.}
Equations~\eqref{eq:JR_query_entries}--\eqref{eq:JR_key_entries} in
Section~\ref{sec:rotary_weighting} give the coefficients of
$\phi_{Q,i,j}$ and $\phi_{K,i,\ell}$ in
Eq.~\eqref{eq:score_rope_turn_response}. Factoring out the common rotary
scalar leaves Eqs.~\eqref{eq:G_query_entries}--\eqref{eq:G_key_entries}.
Both matrices have shape $n_h\times2d_{\mathrm{model}}$.
Since $\mathbf J\mathbf w_{p,i,j}=r_{p,i,j}\mathbf e_{\phi,p,i,j}$,
these expressions retain the cell magnitudes as well as their unit directions.
In particular, the normalization from Section~\ref{sec:positional_sensitivity}
has not been applied to the actual attention score.

	\begin{proof}[Proof of Lemma~\ref{lem:bandwise_frequency_factorization}]
The exact planar identity in
Eq.~\eqref{eq:rotation_difference_factorization} follows by expanding
$\mathbf R(\alpha)$. Substitute $\alpha=h\theta_i$
		into Eqs.~\eqref{eq:JR_query_entries}--\eqref{eq:JR_key_entries}.
		Every entry becomes $2\sin(h\theta_i/2)$ times the corresponding entry in
		Eqs.~\eqref{eq:G_query_entries}--\eqref{eq:G_key_entries}. This proves
		Eq.~\eqref{eq:rope_band_frequency_factorization} without dividing by the
		scalar, including when it is zero.

		Different displacement groups contain disjoint rows and exhaust $\mathcal I$.
Thus Eq.~\eqref{eq:rope_band_gram_sum} follows by summing the
corresponding Gram matrices.
		Dividing by $n_{\mathrm{att}}$ and using $\pi(h)=n_h/n_{\mathrm{att}}$
		gives Eq.~\eqref{eq:rope_band_frequency_factorization}. Equivalently, for any
		joint turn vector,
		\[
		\frac{\|\mathbf J_{\mathrm R,i}\boldsymbol\phi_i\|_2^2}{n_{\mathrm{att}}}
		=\sum_{h:n_h>0}\pi(h)\,4\sin^2(h\theta_i/2)
		\frac{\|\mathbf G_{i,h}\boldsymbol\phi_i\|_2^2}{n_h}.
		\]
		This is the scalar average-squared-response interpretation of the matrix
		identity in the main text.
	\end{proof}

	To identify the mean rotary weight with $S_i$, use the same $\pi$ in
	Section~\ref{sec:positional_sensitivity}. Opposite signed displacements have
	identical squared weights, though their score derivatives can differ.
	Included self-interactions have zero rotary weight but affect the normalization.
	The entries of $\mathbf G_{i,h}$ still contain a frequency-dependent rotation,
	so the identity neither makes this matrix frequency independent nor factors
	its average into $S_i$ times an unweighted average geometry.

	\subsection{Loss weighting, pairwise response bound, and sharpness}
\label{app:loss_weighted_response}

Use $\mathbf a$, $\mathbf y(\mathbf a)$ and the twice continuously
differentiable convex output loss $\ell$ from
Section~\ref{sec:attention_to_loss}. Write
$\mathbf J_y=\partial\mathbf y/\partial\mathbf a$ for brevity and use
$\mathbf B_a$ as defined in Eq.~\eqref{eq:loss_weight_on_scores}.
The downstream map includes the usual attention-score scaling. For a fixed
score change $\delta\mathbf a$, Taylor expansion along the linearized output
change gives Eq.~\eqref{eq:linearized_output_loss_expansion} in
Section~\ref{sec:attention_to_loss}.
This is the quadratic weighting of the \emph{linearized} network response,
not the full nonlinear loss change. Substituting
$\delta\mathbf a=\mathbf J_{\mathrm R,i}\boldsymbol\phi_i$ recovers
$\mathbf H_{\mathrm R,i}$ in Eq.~\eqref{eq:gn_definition}. It acts on one
pair's turn coordinates, not all Cartesian Q/K perturbations.

We prove the upper bound in Proposition~\ref{prop:rope_objective_geometry},
then show order-sharpness with an \mbox{explicit softmax-attention model.}

\subsubsection{Upper-bound proof}
\label{app b.3.1}
\begin{proof}[Upper-bound part of Proposition~\ref{prop:rope_objective_geometry}]
	Apply the assumed $\Gamma_i$ bound to the nonnegative weighted average in
	Lemma~\ref{lem:bandwise_frequency_factorization}:
	\begin{equation}
		\frac{\mathbf J_{\mathrm R,i}^\top\mathbf J_{\mathrm R,i}}{n_{\mathrm{att}}}
		\preceq\Gamma_i\mathbb E_{h\sim\pi}[4\sin^2(h\theta_i/2)]\mathbf I
		=\Gamma_i S_i\mathbf I.
		\label{eq:pairwise_gram_upper_bound}
	\end{equation}
	Then $0\preceq\mathbf B_a\preceq\beta\mathbf I$ gives, for every turn vector,
	\begin{equation}
		\begin{aligned}
		  &0\leq\boldsymbol\phi_i^\top\mathbf H_{\mathrm R,i}\boldsymbol\phi_i
		    =(\mathbf J_{\mathrm R,i}\boldsymbol\phi_i)^\top
		      \mathbf B_a(\mathbf J_{\mathrm R,i}\boldsymbol\phi_i)\\[3pt]
		  &\hspace{1em}\leq\beta\|\mathbf J_{\mathrm R,i}\boldsymbol\phi_i\|_2^2
		    \leq n_{\mathrm{att}}\beta\Gamma_iS_i\|\boldsymbol\phi_i\|_2^2.
		\end{aligned}
		\label{eq:appendix_loss_response_bound}
	\end{equation}
	This proves Eq.~\eqref{eq:rope_band_gn_bounds}; equivalently,
	$0\preceq\mathbf H_{\mathrm R,i}\preceq
	n_{\mathrm{att}}\beta\Gamma_iS_i\mathbf I$.
	If $S_i=0$, the nonnegative rotary weights vanish on every group with
	positive $\pi(h)$, so $\mathbf J_{\mathrm R,i}=0$ and the bound holds with
	equality at zero.
\end{proof}

The loss weight may couple scores at different distances: applying
$\mathbf B_a\preceq\beta\mathbf I$ before distance averaging requires no
block-diagonal assumption. The factors $\beta,\Gamma_i$ retain model- and
data-dependent effects, so the bound does not order total curvature by $S_i$.

\subsubsection{Attaining the linear sensitivity scale with softmax attention}
	\label{app:rope_sharpness}

	The upper bound would be less informative if every admissible response
	vanished much faster than $S_i$. We rule this out by constructing a causal
	attention head with ordinary softmax attention and cross-entropy loss. The
	projections, inputs, head dimension, and loss stay fixed across the family;
	only the RoPE base varies. Within each member, frequencies remain fixed when
	parameters are differentiated. This is a sharpness construction, not a model
	of every training checkpoint or a modification of the PA algorithm.

	\begin{proposition}[Order-sharpness in a causal attention-to-loss model]
		\label{prop:rope_order_sharpness}
		There is a two-token causal attention family with
		$d_{\mathrm{model}}=d_h=4$, standard geometric RoPE frequencies, fixed
		linear projections, and binary cross-entropy loss such that, for pair $i=2$,
		$S_2\to0^+$. The bounds in Proposition~\ref{prop:rope_objective_geometry}
		hold uniformly with $\beta=1/128$ and $\Gamma_2=2$. A fixed unit turn
		vector $\mathbf v_2$ and its corresponding unit Cartesian Q/K direction
		$\boldsymbol\xi_*$ satisfy
		\begin{equation}
			\frac{\mathbf v_2^\top\mathbf H_{\mathrm R,2}\mathbf v_2}
			{n_{\mathrm{att}}S_2}
			=
			\frac{\boldsymbol\xi_*^\top\mathbf H_{\mathrm{GN}}\boldsymbol\xi_*}
			{n_{\mathrm{att}}S_2}
			\longrightarrow c_*>0.
			\label{eq:sharpness_full_and_isolated}
		\end{equation}
		Thus no uniform upper bound over this class can replace its linear $S_i$
		scale by $o(S_i)$ while keeping the other constants bounded independently
		of $S_i$.
	\end{proposition}

The full Q/K-block matrix $\mathbf H_{\mathrm{GN}}$ is defined in
Eq.~\eqref{eq:appendix_full_gn_definition}; the complete parameter ordering is
given in Appendix~\ref{app:full_gn_geometry}.

\begin{proof}
		\textit{A fixed attention model.}
		Let $0<\varepsilon<1$ and set the RoPE base to
		$b=\varepsilon^{-2}$. The standard schedule
		$\theta_i=b^{-2(i-1)/d_h}$ gives $\theta_1=1$ and $\theta_2=\varepsilon$.
		Choose inputs
		$\mathbf x_1=(1,0,0,0)^\top$ and
		$\mathbf x_2=(0,1,0,0)^\top$, and let
		\[
		\mathbf W_Q=\mathbf W_K
		=\begin{bmatrix}
			1&0&1&0\\
			1&0&1&0\\
			1&0&1&0\\
			1&0&1&0
		\end{bmatrix}.
		\]
		All Q/K parameter cells have unit norm. In both pairs and at both positions,
		$\mathbf q_m^{(i)}=\mathbf k_m^{(i)}=(1,0)^\top$.
		The fixed value projection
		$\mathbf W_V=\operatorname{diag}(1,0,0,0)$ produces
		$\mathbf v_1^{\mathrm{val}}=(1,0,0,0)^\top$ and
		$\mathbf v_2^{\mathrm{val}}=\mathbf0$.
		A fixed readout uses the first component of token 2's attention output as a
		scalar classification logit. The score scale is $c=1/\sqrt{d_h}=1/2$.

		\textit{A single parameter-cell turn.}
		Order the unmasked interactions as $(1,1),(2,1),(2,2)$, so
		$n_{\mathrm{att}}=3$. Turn only query cell $\mathbf w_{Q,2,2}$ through an
		angle $\phi$, keeping its norm fixed. Its derivative at zero is
		$\mathbf J(1,0)^\top=(0,1)^\top$, while all other parameter derivatives
		are zero. The total unscaled scores are
		\begin{equation}
			a_{11}=2,\qquad
			a_{21}(\phi)=\cos1+\cos(\varepsilon+\phi),\qquad
			a_{22}(\phi)=1+\cos\phi.
			\label{eq:sharpness_attention_scores}
		\end{equation}
		The sign follows from $h=1-2=-1$ in the past-token interaction.
		Their derivative vector at $\phi=0$ is
		$(0,-\sin\varepsilon,0)^\top$.
		Here the query and key of the perturbed pair are aligned at the current
		state, so every identity-rotation turning term in this direction is zero.
		There is no scale change and no turn in the other pair. Hence the entire
		score \mbox{derivative is RoPE-specific:}
		\begin{equation}
			\mathbf J_a\boldsymbol\xi_*
			=\mathbf J_{\mathrm R,2}\mathbf v_2
			=(0,-\sin\varepsilon,0)^\top,
			\qquad
			\mathbf J_{\mathrm{rem}}\boldsymbol\xi_*=0,
			\label{eq:sharpness_score_direction}
		\end{equation}
		where $\mathbf v_2=(0,1,0,0,0,0,0,0)^\top$ selects the query-cell turn
		in the established Q-then-K order, and $\boldsymbol\xi_*$ has only
		$\boldsymbol\xi_{Q,2,2}=(0,1)^\top$ nonzero. Both directions have unit norm.

		\textit{Actual softmax and output-loss weighting.}
		Let $\sigma(t)=(1+e^{-t})^{-1}$. Token 2's attention probability on token 1,
		and thus the scalar readout logit at the current state, is
		\begin{equation}
			t_\varepsilon
			=\sigma\!\left(c\,[\cos1+\cos\varepsilon-2]\right).
			\label{eq:sharpness_softmax_output}
		\end{equation}
		Use the positive-label binary cross-entropy
		$\ell(z)=\log(1+e^{-z})$, equivalently two output logits $(z,0)$.
		Then $\ell''(z)=\sigma(z)(1-\sigma(z))>0$.
		The score-to-logit derivative is
		$c\,t_\varepsilon(1-t_\varepsilon)(0,1,-1)$, so
		\begin{equation}
			\mathbf B_a
			=\chi_\varepsilon
			\begin{bmatrix}0&0&0\\0&1&-1\\0&-1&1\end{bmatrix},
			\qquad
			\chi_\varepsilon
			:=c^2\ell''(t_\varepsilon)
			t_\varepsilon^2(1-t_\varepsilon)^2.
			\label{eq:sharpness_downstream_weight}
		\end{equation}
		This weight is not prescribed to contain $S_2$: it is obtained by
		differentiating the softmax and the fixed cross-entropy loss. Its nonzero
		cross term couples the distance-$-1$ and distance-$0$ scores.
		Since $\ell''\leq1/4$ and $t^2(1-t)^2\leq1/16$, its largest eigenvalue
		satisfies $2\chi_\varepsilon\leq c^2/32=1/128$.
		Moreover,
		\begin{equation}
			t_\varepsilon\longrightarrow
			t_0:=\sigma\!\left(c(\cos1-1)\right)\in(0,1),
			\qquad
			\chi_\varepsilon\longrightarrow
			\chi_0:=c^2\ell''(t_0)t_0^2(1-t_0)^2>0.
			\label{eq:sharpness_positive_limit}
		\end{equation}

		\textit{Uniform control of the remaining geometry.}
		The displacement groups have $n_{-1}=1$ and $n_0=2$.
		Eqs.~\eqref{eq:G_query_entries}--\eqref{eq:G_key_entries} then give the matrices
		\begin{align}
			\mathbf G_{2,-1}
			&=\cos(\varepsilon/2)(0,1,0,0,-1,0,0,0),\nonumber\\
			\mathbf G_{2,0}
			&=\begin{bmatrix}
				1&0&0&0&-1&0&0&0\\
				0&1&0&0&0&-1&0&0
			\end{bmatrix}.
			\label{eq:sharpness_remaining_matrices}
		\end{align}
		Consequently,
		$\|\mathbf G_{2,-1}\|_{\mathrm{op}}^2/n_{-1}
		=2\cos^2(\varepsilon/2)\leq2$ and
		$\|\mathbf G_{2,0}\|_{\mathrm{op}}^2/n_0=1$.
		Thus $\Gamma_2=2$ is uniform, including the zero-rotary-weight self group.
		The first pair has the same bound, with $\varepsilon$ replaced by $1$.
		All ordinary turning coefficients vanish at this aligned state, and each
		row of the Cartesian remainder matrix has at most four scale coefficients
		of magnitude at most one. Hence
		$\|\mathbf J_{\mathrm{rem}}\|_{\mathrm{op}}
		\leq\|\mathbf J_{\mathrm{rem}}\|_{\mathrm F}\leq\sqrt{12}$ uniformly as well.
		No model or bound constant \mbox{grows as $S_2$ decreases.}

		\textit{The attainable $S_2$ scale.}
		The main-text interaction-count distribution has
		$\pi(-1)=1/3$ and $\pi(0)=2/3$. It yields \mbox{the following sensitivity}
		\begin{equation}
			S_2=\frac43\sin^2(\varepsilon/2).
			\label{eq:sharpness_sensitivity}
		\end{equation}
		Equations~\eqref{eq:sharpness_score_direction}
		and~\eqref{eq:sharpness_downstream_weight} imply
		\begin{equation}
			\begin{aligned}
				\mathbf v_2^\top\mathbf H_{\mathrm R,2}\mathbf v_2
				&=\boldsymbol\xi_*^\top\mathbf H_{\mathrm{GN}}\boldsymbol\xi_*\\
				&=\chi_\varepsilon\sin^2\varepsilon
				=n_{\mathrm{att}}\chi_\varepsilon
				\cos^2(\varepsilon/2)S_2.
			\end{aligned}
			\label{eq:sharpness_exact_response}
		\end{equation}
		The normalized ratio therefore tends to
		$c_*:=\chi_0>0$, proving Eq.~\eqref{eq:sharpness_full_and_isolated}
		and the sharpness part of Proposition~\ref{prop:rope_objective_geometry}.
		In particular, positive finite constants $c_-,c_+$ and
		$\varepsilon_0>0$ exist such that
		\[
		c_-S_2
		\leq\frac{\mathbf v_2^\top\mathbf H_{\mathrm R,2}\mathbf v_2}
		{n_{\mathrm{att}}}
		\leq c_+S_2,
		\qquad 0<\varepsilon\leq\varepsilon_0.
		\]
		If a uniform bound with $C\,g(S_2)$ instead of a constant times $S_2$
		held for this class, with $C$ independent of $\varepsilon$ and
		$g(s)=o(s)$, division by $S_2$ would force the left-hand ratio to zero,
		contradicting its positive limit.
	\end{proof}

	The conditional lower-bound assumptions are also realizable in this example.
	On the one-dimensional turn subspace $\mathbf U_2=\mathbf v_2$, the
	remaining normalized response in Eq.~\eqref{eq:active_weighted_geometry}
	is $\cos^2(\varepsilon/2)\geq\cos^2(1/2)>0$. Its score response is
	along $(0,1,0)^\top$, where the downstream Rayleigh quotient is
	$\chi_\varepsilon$. Continuity and positivity on $[0,1]$ give a common
	lower bound $\mu=\min_{0\leq\varepsilon\leq1}\chi_\varepsilon>0$.
	Thus the attention and loss nondegeneracy conditions hold on this direction,
	although they do not hold on the entire turn space.

	The construction shows that the linear $S_i$ order is attainable, including
	along a direction of the full Q/K-block GGN where the remainder does not
	cancel it. It does not make the numerical constants in every bound optimal,
	assert a positive lower bound in all directions, or characterize the exact
	nonlinear Hessian of a pretrained Transformer. Frequencies are fixed within
	each member; varying the base only establishes uniform sharpness across the
	admissible class. In particular, a fixed finite frequency grid in one trained
	model need not exhibit the limiting regime. A coarser upper bound independent
	of $S_i$ remains possible using $S_i\leq4$; what cannot be uniformly improved
	is the stated small-$S_i$ order under bounded remaining geometry.

	\subsection{All Q/K perturbations and the full local GGN}
	\label{app:full_score_aggregation}
	\label{app:full_gn_geometry}

	To include scale changes, all pairs, and their interactions, collect the
	Cartesian cell perturbations in a fixed order:
	\begin{align}
		\boldsymbol\xi_{p,i}
		&=\bigl(\boldsymbol\xi_{p,i,1}^\top,\ldots,
		\boldsymbol\xi_{p,i,d_{\mathrm{model}}}^\top\bigr)^\top
		\in\mathbb R^{2d_{\mathrm{model}}},\nonumber\\
		\boldsymbol\xi_p
		&=\bigl(\boldsymbol\xi_{p,1}^\top,\ldots,
		\boldsymbol\xi_{p,N}^\top\bigr)^\top,
		\qquad p\in\{Q,K\},\nonumber\\
		\boldsymbol\xi
		&=\bigl(\boldsymbol\xi_Q^\top,\boldsymbol\xi_K^\top\bigr)^\top
		\in\mathbb R^{4Nd_{\mathrm{model}}}.
		\label{eq:appendix_qk_vectorization}
	\end{align}
	Each $\boldsymbol\xi_{p,i,j}\in\mathbb R^2$ has scale and turn coordinates
	$s_{p,i,j}=\langle\boldsymbol\xi_{p,i,j},\mathbf e_{r,p,i,j}\rangle/r_{p,i,j}$
	and
	$\phi_{p,i,j}=\langle\boldsymbol\xi_{p,i,j},\mathbf e_{\phi,p,i,j}\rangle/r_{p,i,j}$.
	Thus $\boldsymbol\phi_i$ is a linear function of $\boldsymbol\xi$ at the
	fixed state, not an independent perturbation.

	Order the interactions as $(m_k,n_k)$, $k=1,\ldots,n_{\mathrm{att}}$, and set
	\begin{equation}
		\mathbf a=(a_{m_1n_1},\ldots,
		a_{m_{n_{\mathrm{att}}}n_{n_{\mathrm{att}}}})^\top,
		\qquad a_{mn}=\sum_{i=1}^{N}a_{mn}^{(i)}.
		\label{eq:appendix_total_score_vector}
	\end{equation}
	Let $\mathbf J_a=\partial\mathbf a/\partial(\mathbf W_Q,\mathbf W_K)$ use
	this interaction order and the parameter order in
	Eq.~\eqref{eq:appendix_qk_vectorization}. Its product with $\boldsymbol\xi$
	gives the total-score changes. Define the components in the same order:
	\begin{align}
		\mathbf J_{\mathrm R,i}\boldsymbol\phi_i
		&=\operatorname{col}_{(m,n)\in\mathcal I}
		(\delta a_{\mathrm R,mn}^{(i)}),
		\label{eq:def_bandwise_rope_operator}\\
		\mathbf J_{\mathrm{rem}}\boldsymbol\xi
		&=\operatorname{col}_{(m,n)\in\mathcal I}
		\left(\sum_i\delta a_{\mathrm{rem},mn}^{(i)}\right).
		\label{eq:def_residual_operator}
	\end{align}
	Here $\operatorname{col}$ stacks scalar entries. The first identity restates
	Eq.~\eqref{eq:score_turn_jacobian_definition}; the second defines the
	remainder map using Eq.~\eqref{eq:interaction_residual_variation}.
	Its scale terms can still depend on RoPE.

	\begin{lemma}[Aggregation of the RoPE-specific turning response]
		\label{lem:bandwise_rope_aggregation}
		For the parameter and interaction orders above,
		\begin{equation}
			\mathbf J_a\boldsymbol\xi
			=\mathbf J_{\mathrm{rem}}\boldsymbol\xi
			+\sum_i\mathbf J_{\mathrm R,i}\boldsymbol\phi_i.
			\label{eq:full_jacobian_aggregation}
		\end{equation}
	\end{lemma}
	\begin{proof}
		For each interaction, Eq.~\eqref{eq:interaction_rope_decomposition} gives
		$\delta a_{mn}=\sum_i\delta a_{\mathrm{rem},mn}^{(i)}
		+\sum_i\delta a_{\mathrm R,mn}^{(i)}$.
		Stack these equalities using Eqs.~\eqref{eq:def_bandwise_rope_operator}
		and~\eqref{eq:def_residual_operator}.
	\end{proof}

	\noindent\textbf{Keeping interactions in the loss geometry.}
	The full GGN for this Q/K parameter block is
	\begin{equation}
		\mathbf H_{\mathrm{GN}}:=\mathbf J_a^\top\mathbf B_a\mathbf J_a.
		\label{eq:appendix_full_gn_definition}
	\end{equation}
	Writing $\|\mathbf v\|_{\mathbf B_a}^2=\mathbf v^\top\mathbf B_a\mathbf v$,
	Lemma~\ref{lem:bandwise_rope_aggregation} gives
	\begin{equation}
		\boldsymbol\xi^\top\mathbf H_{\mathrm{GN}}\boldsymbol\xi
		=\left\|\mathbf J_{\mathrm{rem}}\boldsymbol\xi
		+\sum_i\mathbf J_{\mathrm R,i}\boldsymbol\phi_i\right\|_{\mathbf B_a}^2.
		\label{eq:gn_residual_rope_decomposition}
	\end{equation}
	The loss weights the sum of the score changes, not their squared sizes
	separately. Expanding the square produces cross terms between pairs and with
	the remainder; these can have either sign. Thus
	$\mathbf H_{\mathrm R,i}$ is neither an independent additive Hessian block
	nor the difference between the GGN with and without RoPE. The next bound
	controls the cross terms instead of assuming that they vanish.

	\begin{proposition}[Upper bound for the full local GGN]
		\label{prop:full_gn_upper_bound}
		Suppose $0\preceq\mathbf B_a\preceq\beta\mathbf I$,
		$\|\mathbf J_{\mathrm{rem}}\|_{\mathrm{op}}\leq M$, and
		$\mathbf G_{i,h}^\top\mathbf G_{i,h}/n_h\preceq\Gamma_i\mathbf I$
		for all pairs and nonempty distance groups, with $\beta,M,\Gamma_i\geq0$.
		Then every Q/K perturbation satisfies
		\begin{equation}
			\tfrac12\boldsymbol\xi^\top\mathbf H_{\mathrm{GN}}\boldsymbol\xi
			\leq\beta M^2\|\boldsymbol\xi\|_2^2
			+\beta n_{\mathrm{att}}N
			\sum_i\Gamma_iS_i\|\boldsymbol\phi_i\|_2^2.
			\label{eq:full_gn_upper_bound}
		\end{equation}
	\end{proposition}
	\begin{proof}
		Use $\tfrac12\|u+v\|_{\mathbf B_a}^2
		\leq\|u\|_{\mathbf B_a}^2+\|v\|_{\mathbf B_a}^2$
		in Eq.~\eqref{eq:gn_residual_rope_decomposition}.
		The remainder term is at most $\beta M^2\|\boldsymbol\xi\|_2^2$.
		For the sum of turning responses, Cauchy--Schwarz and
		Eq.~\eqref{eq:pairwise_gram_upper_bound} give
		\[
		\left\|\sum_i\mathbf J_{\mathrm R,i}\boldsymbol\phi_i\right\|_{\mathbf B_a}^2
		\leq\beta N\sum_i\|\mathbf J_{\mathrm R,i}\boldsymbol\phi_i\|_2^2
		\leq\beta n_{\mathrm{att}}N
		\sum_i\Gamma_iS_i\|\boldsymbol\phi_i\|_2^2.
		\]
		Adding the two bounds proves the result.
	\end{proof}

	The first term controls the remainder; the second exposes the sensitivity
	weights even when all pairs are \mbox{considered together. However,}
	\[
	\|\boldsymbol\phi_i\|_2^2
	=\sum_{p,j}
	\frac{\|\mathbf\Pi_{\phi,p,i,j}\boldsymbol\xi_{p,i,j}\|_2^2}{r_{p,i,j}^2},
	\qquad
	\mathbf\Pi_{\phi,p,i,j}:=
	\mathbf e_{\phi,p,i,j}\mathbf e_{\phi,p,i,j}^\top.
	\]
	Cell norms and data-dependent factors therefore remain in the bound.
	It does not identify the full nonlinear loss Hessian, order total curvature
	by $S_i$, or imply Assumption~\ref{ass:conditional_loss_bound} without further
	conditions.

	\subsection{Joint cancellations and conditional lower bounds}
	\label{app:curvature_scope}

	An upper response bound does not imply a positive response in every
	direction. Joint turns can cancel, and the upper-bound assumptions also
	permit a downstream weight that vanishes on the response. We first identify
	a structural cancellation and then state precisely what a lower bound needs.

	\begin{lemma}[Common-turn cancellation]
		\label{lem:common_turn_cancellation}
		Let $\mathbf c_i=(1,\ldots,1)^\top\in\mathbb R^{2d_{\mathrm{model}}}$
		represent a common turn of all query and key cells of pair $i$. Then
		\begin{equation}
			\mathbf J_{\mathrm R,i}\mathbf c_i=0,
			\qquad \mathbf G_{i,h}\mathbf c_i=0.
			\label{eq:common_turn_null}
		\end{equation}
		Consequently, the corresponding Gram and GGN matrices cannot have a strictly
		positive identity lower bound on the entire joint turn space.
	\end{lemma}
	\begin{proof}
		A common cell rotation gives $\mathbf q'=\mathbf R(\alpha)\mathbf q$ and
		$\mathbf k'=\mathbf R(\alpha)\mathbf k$. Since planar rotations commute,
		\[
		(\mathbf q')^\top\mathbf R(h\theta_i)\mathbf k'
		=\mathbf q^\top\mathbf R(-\alpha)\mathbf R(h\theta_i)
		\mathbf R(\alpha)\mathbf k
		=\mathbf q^\top\mathbf R(h\theta_i)\mathbf k.
		\]
		The same invariance holds with $\mathbf R(h\theta_i)-\mathbf I$ instead of
		$\mathbf R(h\theta_i)$. Differentiating in $\alpha$ gives
		$\mathbf J_{\mathrm R,i}\mathbf c_i=0$.
		The sum of the entries of a row of $\mathbf G_{i,h}$ is
		\[
		(\mathbf J\mathbf q)^\top\mathbf Q\mathbf k
		+\mathbf q^\top\mathbf Q\mathbf J\mathbf k=0,
		\qquad \mathbf Q=\mathbf R(h\theta_i/2)\mathbf J,
		\]
		because $\mathbf J^\top=-\mathbf J$ and $\mathbf Q\mathbf J=\mathbf J\mathbf Q$.
		This also proves the second identity when the scalar rotary weight is zero.
	\end{proof}

	Inputs or parameters can create additional null directions, and
	$\mathbf B_a$ can annihilate a nonzero score response. In particular,
	$\mathbf B_a=0$ satisfies the upper-bound assumptions but gives
	$\mathbf H_{\mathrm R,i}=0$ even if $S_i>0$. A positive lower bound
	therefore requires additional nondegeneracy conditions.

	\noindent\textbf{A condition on the combined response, rather than every distance.}
	For $S_i>0$, define normalized rotary weights
	\begin{equation}
		\omega_i(h)
		:=\frac{\pi(h)\,4\sin^2(h\theta_i/2)}{S_i},
		\qquad \sum_{h:n_h>0}\omega_i(h)=1.
		\label{eq:normalized_rotary_weights}
	\end{equation}
	These are analytical weights, \mbox{not attention probabilities.} They are positive
	only at distances carrying nonzero rotary weight. The exact identity in
	Section~\ref{sec:rotary_weighting} becomes
	\begin{equation}
		\frac{\mathbf J_{\mathrm R,i}^{\top}\mathbf J_{\mathrm R,i}}
		{n_{\mathrm{att}}}
		=S_i\sum_{h:n_h>0}\omega_i(h)
		\frac{\mathbf G_{i,h}^{\top}\mathbf G_{i,h}}{n_h}.
		\label{eq:normalized_rotary_gram}
	\end{equation}
	This separates a scalar scale from a \emph{rotary-weighted} remaining
	geometry. That geometry still depends on frequency and can be singular;
	factoring out $S_i$ alone proves no lower bound.

	\begin{proposition}[Conditional two-sided bound on an active turn subspace]
		\label{prop:restricted_rope_curvature}
		Suppose $S_i>0$, and let $\mathbf U_i$ have orthonormal columns spanning a
		nonempty chosen subspace of the joint turn coordinates. Assume
		\begin{equation}
			\gamma_i\mathbf I
			\preceq
			\sum_{h:n_h>0}\omega_i(h)
			\frac{\mathbf U_i^\top\mathbf G_{i,h}^\top
				\mathbf G_{i,h}\mathbf U_i}{n_h}
			\preceq\Gamma_i\mathbf I,
			\qquad 0<\gamma_i\leq\Gamma_i,
			\label{eq:active_weighted_geometry}
		\end{equation}
		and, for every
		$\mathbf z\in\operatorname{range}(\mathbf J_{\mathrm R,i}\mathbf U_i)$,
		\begin{equation}
			\mu\|\mathbf z\|_2^2
			\leq\mathbf z^\top\mathbf B_a\mathbf z
			\leq\beta\|\mathbf z\|_2^2,
			\qquad 0<\mu\leq\beta.
			\label{eq:active_downstream_curvature}
		\end{equation}
		These conditions yield the following bounds:
		\begin{equation}
			n_{\mathrm{att}}\mu\gamma_iS_i\mathbf I
			\preceq\mathbf U_i^\top\mathbf H_{\mathrm R,i}\mathbf U_i
			\preceq n_{\mathrm{att}}\beta\Gamma_iS_i\mathbf I.
			\label{eq:restricted_gn_bounds}
		\end{equation}
	\end{proposition}
	\begin{proof}
		For any subspace-coordinate vector $\mathbf t$, set
		$\boldsymbol\phi_i=\mathbf U_i\mathbf t$. Orthonormality gives
		$\|\boldsymbol\phi_i\|_2=\|\mathbf t\|_2$.
		Equations~\eqref{eq:normalized_rotary_gram}
		and~\eqref{eq:active_weighted_geometry} imply
		\[
		n_{\mathrm{att}}\gamma_i S_i\|\mathbf t\|_2^2
		\leq\|\mathbf J_{\mathrm R,i}\mathbf U_i\mathbf t\|_2^2
		\leq n_{\mathrm{att}}\Gamma_i S_i\|\mathbf t\|_2^2.
		\]
		Apply Eq.~\eqref{eq:active_downstream_curvature} to
		$\mathbf z=\mathbf J_{\mathrm R,i}\mathbf U_i\mathbf t$ and use
		$\mathbf t^\top\mathbf U_i^\top\mathbf H_{\mathrm R,i}\mathbf U_i\mathbf t
		=\mathbf z^\top\mathbf B_a\mathbf z$. The resulting scalar inequalities
		for every $\mathbf t$ prove the matrix statement.
	\end{proof}

	The first condition means that turns in the chosen subspace produce a
	nonvanishing combined score response after the explicit rotary scale is
	removed. The second means that the downstream loss still detects those
	responses. Together they make $S_i$ a lower as well as an upper scale.
	The earlier per-distance condition
	\begin{equation}
		\gamma_i\mathbf I
		\preceq
		\frac{\mathbf U_i^\top\mathbf G_{i,h}^\top
			\mathbf G_{i,h}\mathbf U_i}{n_h}
		\preceq\Gamma_i\mathbf I
		\label{eq:active_subspace_geometry}
	\end{equation}
	for every group with nonzero rotary weight is sufficient for
	Eq.~\eqref{eq:active_weighted_geometry}, by taking its convex combination
	with weights $\omega_i(h)$. The combined condition is weaker: different
	distances may reveal different directions, even when no single group has
	full column rank on the subspace.

	Removing the common-turn direction alone guarantees neither condition.
	Uniform same-order scaling across a family additionally requires
	$\mu,\gamma_i$ to stay bounded away from zero and $\beta,\Gamma_i$ to stay
	bounded above. Otherwise the lower constants can hide another vanishing
	factor. When $S_i=0$, the isolated response is zero and no positive lower
	bound is claimed. These results concern the isolated response: a lower bound
	for the full Q/K-block GGN would also need to prevent cancellation with the
	other responses in Eq.~\eqref{eq:gn_residual_rope_decomposition}.

	\section{Practical Profile and Implementation Details}
	\label{app:profile_details}

	\subsection{Analytic and practical PA profiles}
	\label{app:pa_profiles}

	These profiles use the same cellwise operator and finite update. They differ
	only in their fixed multipliers. To distinguish the strengths locally, write
	$\kappa_{\mathrm{ana}}$ for the analytic rule and
	$\kappa_{\mathrm{LF}}$ for the low-frequency surrogate.
	For a fixed finite displacement distribution $\pi$, Taylor expansion gives
the expression in Eq.~\eqref{eq:low_frequency_sensitivity} in
Section~\ref{sec:pa_minimal_correction}.
	Consequently, the leading-order substitution in
	$p_i^{\mathrm{ana}}=(1+\kappa_{\mathrm{ana}}S_i)^{-1}$ gives
the strength conversion in Eq.~\eqref{eq:pa_profile_strength_conversion}.
	Equation~\eqref{eq:practical_pa_multiplier} uses $\kappa_{\mathrm{LF}}$
for the rescaled strength; experimental reporting abbreviates this as
$\kappa$. This is the current standard PA profile. The approximation
	is local to small relevant rotary angles, not uniform over the full frequency
	grid. Equal numerical strengths in the two formulas generally do not match
	their attenuation. If $\mu_2=0$, the distribution is supported at $h=0$,
	so $S_i=0$ and the matched strength is $\kappa_{\mathrm{LF}}=0$.
	Both exact and surrogate multipliers are precomputed, so neither requires
	extra training-time forward or backward passes.

%
	\subsection{Finite map, storage layout, and numerical conventions}
	\label{app:implementation}

	The ideal update remains Eq.~\eqref{eq:pa_base_local_coordinates}; it is not an
	exponential scale map or the exact polar representation of an additive
	endpoint. Appendix~\ref{app:pa_finite_realization} quantifies its second-order
	difference from the local preconditioned increment. The base increment is
	formed before PA: the recorded implementation uses the bias-corrected Adam
	direction for PA-AdamW and the direction after momentum, Newton--Schulz
	orthogonalization, and shape scaling for PA-Muon.

	The documented Q/K storage shape is
	$[n_{\mathrm{head}}d_h,d_{\mathrm{model}}]$, reshaped to
	$[n_{\mathrm{head}},d_h,d_{\mathrm{model}}]$. Its RoPE-coupled coordinates
	are half-split pairs $(i,i+d_h/2)$ within each head and input column.
	The adjacent coordinates in the mathematical cell definition denote these
	pairs after permutation. The cached multiplier is shared across cells with
	the same frequency index; local directions still depend on each cell.

	For a cell $\mathbf w=(x,y)^\top$ and a base direction
$\mathbf d=(d_x,d_y)^\top$, let
$\boldsymbol\Delta^{\mathrm{base}}=-\eta\mathbf d$
denote the increment in base optimization that excludes decoupled
weight decay, where $\eta$ is the learning rate.
To avoid numerical instability for cells with very small norms,
we use the squared-radius floor
$r_\epsilon^2=\max\{x^2+y^2,\epsilon_r\}$ with
$\epsilon_r=10^{-8}$.
The numerical PA update is
	\begin{equation}
		s_\epsilon=-\eta\frac{xd_x+yd_y}{r_\epsilon^2},
		\qquad
		\phi_\epsilon=\eta p_i\frac{yd_x-xd_y}{r_\epsilon^2},
		\qquad
		\widehat{\mathbf w}=(1+s_\epsilon)\mathbf R(\phi_\epsilon)\mathbf w.
		\label{eq:numerical_pa_map}
	\end{equation}
	With an inactive floor, these are exactly $s_A$ and $p_i\phi_A$ in the main
	text.

	Let $\widehat{\mathbf w}$ denote the endpoint obtained
after applying the PA scale--rotation update to the
pre-update cell $\mathbf w$.
Weight decay is then added separately using the same
pre-update parameter:
\begin{equation}
    \mathbf w^+
    =\widehat{\mathbf w}-\eta\omega\mathbf w,
    \label{eq:pa_then_decay_update}
\end{equation}
where $\omega$ is the weight-decay coefficient.
The convergence analysis in Appendix~\ref{app:pa_convergence}
concerns the ideal PA update without the numerical radius floor
or the separate weight-decay term. PA adds $\mathcal O(|\mathbf W_Q|+|\mathbf W_K|)$ arithmetic
	and a cached profile, without another per-parameter moment or curvature tensor.

	\section{Optimization Guarantees and Proofs}
	\label{app:pa_convergence}

	These results concern the ideal finite map, not its first-order approximation.
	They do not assume the structured loss bound of
	Assumption~\ref{ass:conditional_loss_bound}. We first prove one smoothness
	inequality along the finite path, then reuse it for deterministic gradients,
	unbiased stochastic gradients, and general descent-related directions.

	\subsection{One finite-map bound for all three settings}
	\label{app:metric_retraction_framework}

	Use the cell index set $\mathcal C$, map
	$\operatorname{Retr}_{\mathbf W}$, and blockwise operator
	$\mathbf P_{\mathbf W}$ from Appendix~\ref{app:conditional_conditioning}.
	All multipliers are fixed in $[p_{\min},1]$, with $p_{\min}>0$, while their
	local bases vary with $\mathbf W$. Hence
	\begin{equation}
		p_{\min}\mathbf I\preceq\mathbf P_{\mathbf W}\preceq\mathbf I,
		\qquad
		\|\mathbf P_{\mathbf W}\mathbf v\|_2^2
		\leq\mathbf v^\top\mathbf P_{\mathbf W}\mathbf v
		=:\|\mathbf v\|_{\mathbf P_{\mathbf W}}^2.
		\label{eq:appendix_metric_bounds}
	\end{equation}
	Let $\mathbf W_0$ be deterministic and define
	$\Delta_f=f(\mathbf W_0)-f_{\inf}$,
	$\mathbf g_t=\nabla f(\mathbf W_t)$, and
	$\mathbf P_t=\mathbf P_{\mathbf W_t}$.
	The objective is continuously differentiable, bounded below by $f_{\inf}$,
	and has an $L$-Lipschitz gradient, $L>0$, in the flattened parameter coordinates.

	Fix a proof margin $c_r\in(0,1)$. A tangent step is \emph{admissible} when
	$|s_c|=|\langle\boldsymbol\xi_c,\mathbf e_{r,c}\rangle|/r_c\leq c_r$
	for every cell, so $1+s_c\geq1-c_r>0$. This is a condition on the step,
	not an added clipping rule.
	For a bound $M\geq0$ on the \mbox{current gradient, define}
	\begin{equation}
		L_{\mathrm{PA}}(M)
		:=L(1+c_r)^2+\frac{2+c_r}{r_{\min}}M.
		\label{eq:unified_pa_smoothness_constant}
	\end{equation}

	\begin{lemma}[Smoothness along the finite scale--turn map]
		\label{lem:pa_finite_descent}
		At a state $\mathbf W$ with cell radii at least $r_{\min}>0$ and
		$\|\nabla f(\mathbf W)\|_2\leq M$, every admissible increment satisfies
		\begin{equation}
			f(\operatorname{Retr}_{\mathbf W}(\boldsymbol\xi))
			\leq f(\mathbf W)+\langle\nabla f(\mathbf W),\boldsymbol\xi\rangle
			+\frac{L_{\mathrm{PA}}(M)}2\|\boldsymbol\xi\|_2^2.
			\label{eq:retraction_descent_model}
		\end{equation}
	\end{lemma}

	\begin{proof}
		For one cell, write $\boldsymbol\xi=r(s\mathbf e_r+\phi\mathbf e_\phi)$
		and follow the exact path
		$\boldsymbol\gamma(\tau)=(1+\tau s)\mathbf R(\tau\phi)\mathbf w$,
		$0\leq\tau\leq1$. With $\mathbf u(\tau)=\mathbf R(\tau\phi)\mathbf e_r$,
		\begin{align*}
			\boldsymbol\gamma'(\tau)
			&=r[s\mathbf u(\tau)+(1+\tau s)\phi\mathbf J\mathbf u(\tau)],\\
			\boldsymbol\gamma''(\tau)
			&=r[2s\phi\mathbf J\mathbf u(\tau)-(1+\tau s)\phi^2\mathbf u(\tau)].
		\end{align*}
		Orthogonality, $|s|\leq c_r$, and $r\geq r_{\min}$ imply
		\[
		\|\boldsymbol\gamma'(\tau)\|_2\leq(1+c_r)\|\boldsymbol\xi\|_2,
		\qquad
		\|\boldsymbol\gamma''(\tau)\|_2
		\leq\frac{2+c_r}{r_{\min}}\|\boldsymbol\xi\|_2^2.
		\]
		The same estimates hold for the full path, including additive non-PA
		coordinates. For the second bound, combine cells using
		$(\sum_c\|\boldsymbol\xi_c\|_2^4)^{1/2}\leq\sum_c\|\boldsymbol\xi_c\|_2^2$.
		Since $\boldsymbol\gamma(0)=\mathbf W$ and
		$\boldsymbol\gamma'(0)=\boldsymbol\xi$, integration gives
		\[
		\|\boldsymbol\gamma(\tau)-\mathbf W\|_2
		\leq\tau(1+c_r)\|\boldsymbol\xi\|_2,
		\qquad
		\|\boldsymbol\gamma'(\tau)-\boldsymbol\xi\|_2
		\leq\tau\frac{2+c_r}{r_{\min}}\|\boldsymbol\xi\|_2^2.
		\]
		For $H(\tau)=f(\boldsymbol\gamma(\tau))$,
		\begin{align*}
			H'(\tau)-H'(0)
			&=\langle\nabla f(\boldsymbol\gamma(\tau))-\nabla f(\mathbf W),
			\boldsymbol\gamma'(\tau)\rangle
			+\langle\nabla f(\mathbf W),\boldsymbol\gamma'(\tau)-\boldsymbol\xi\rangle\\
			&\leq\tau L_{\mathrm{PA}}(M)\|\boldsymbol\xi\|_2^2.
		\end{align*}
		Integrating once more proves the claim. Only the gradient bound at the current
		state is used; the curved path's second-order effect is explicitly retained.
	\end{proof}

	For any direction $\mathbf d$, applying this lemma to the admissible step
	$\boldsymbol\xi=-\eta\mathbf P_{\mathbf W}\mathbf d$ and using
	Eq.~\eqref{eq:appendix_metric_bounds} yields \mbox{the common bound}
	\begin{equation}
		f(\operatorname{Retr}_{\mathbf W}(-\eta\mathbf P_{\mathbf W}\mathbf d))
		\leq f(\mathbf W)-\eta\langle\nabla f(\mathbf W),\mathbf P_{\mathbf W}\mathbf d\rangle
		+\frac{\eta^2 L_{\mathrm{PA}}(M)}2\|\mathbf d\|_{\mathbf P_{\mathbf W}}^2.
		\label{eq:pa_direction_descent_bound}
	\end{equation}
	The two update terms separate descent alignment from direction size, allowing
	the same inequality to handle all \mbox{three specializations below.}

	\subsection{Deterministic gradients and the explicit step-size threshold}
	\label{app:metric_convergence_proofs}

	\begin{proof}[Proof of Theorem~\ref{thm:pa_convergence}]
		If $\Delta_f=0$, smoothness and the lower bound imply $\mathbf g_0=0$,
		so the update stays fixed and any $\eta_0>0$ suffices.
		Otherwise define $M_0=\sqrt{2L\Delta_f}$ and
		\begin{equation}
			\eta_0:=\min\left\{\frac1{L_{\mathrm{PA}}(M_0)},
			\frac{c_rr_{\min}}{M_0}\right\}.
			\label{eq:deterministic_stepsize}
		\end{equation}
		The ordinary smoothness inequality evaluated at
		$\mathbf W-L^{-1}\nabla f(\mathbf W)$ gives
		\[
		\|\nabla f(\mathbf W)\|_2^2\leq2L[f(\mathbf W)-f_{\inf}].
		\]
		We prove nonincrease by induction. If $f(\mathbf W_t)\leq f(\mathbf W_0)$,
		then $\|\mathbf g_t\|_2\leq M_0$ and the scale coordinates of
		$-\eta\mathbf P_t\mathbf g_t$ satisfy
		$|s_{c,t}|\leq\eta\|\mathbf g_t\|_2/r_{\min}\leq c_r$.
		Thus the step is admissible. Taking $\mathbf d=\mathbf g_t$ in
		Eq.~\eqref{eq:pa_direction_descent_bound} gives
		\begin{equation}
			f(\mathbf W_{t+1})
			\leq f(\mathbf W_t)
			-\eta(1-\eta L_{\mathrm{PA}}(M_0)/2)\|\mathbf g_t\|_{\mathbf P_t}^2
			\leq f(\mathbf W_t)-\frac\eta2\|\mathbf g_t\|_{\mathbf P_t}^2.
			\label{eq:deterministic_descent}
		\end{equation}
		This closes the induction. Summing gives
		$\frac\eta2\sum_{t<T}\|\mathbf g_t\|_{\mathbf P_t}^2\leq\Delta_f$.
		Since $\|\mathbf g_t\|_{\mathbf P_t}^2\geq p_{\min}\|\mathbf g_t\|_2^2$,
		Eq.~\eqref{eq:pa_rate} follows. The radius bound is assumed along the iterates;
		the proof ensures the relative scale margin, not a uniform radius lower \mbox{bound by itself.}
	\end{proof}

	\subsection{Unbiased stochastic gradients}
	\label{app:pa_stochastic}

	Let $\mathcal F_t$ be the history before sampling iteration $t$'s direction,
	with $\mathbf W_t$, $\mathbf g_t$, and $\mathbf P_t$ measurable, and write
	$\mathbb E_t=\mathbb E[\,\cdot\mid\mathcal F_t]$.
	For $\widetilde{\mathbf g}_t=\mathbf g_t+\boldsymbol\zeta_t$, assume
	$\mathbb E_t\boldsymbol\zeta_t=0$ and
	$\mathbb E_t\|\boldsymbol\zeta_t\|_{\mathbf P_t}^2\leq\sigma^2$.
	In addition to the smoothness and lower-bound assumptions above, assume
	almost surely that all visited cell radii are at least $r_{\min}$,
	$\|\mathbf g_t\|_2\leq M<\infty$, and every realized step
	$-\eta\mathbf P_t\widetilde{\mathbf g}_t$ is admissible.
	Set $\overline L_{\mathrm{PA}}=L_{\mathrm{PA}}(M)$.

	\begin{theorem}[Stochastic first-order rate]
		\label{thm:stochastic_pa_metric}
		For $\mathbf W_{t+1}=\operatorname{Retr}_{\mathbf W_t}
		(-\eta\mathbf P_t\widetilde{\mathbf g}_t)$ under these assumptions,
		every constant $0<\eta\leq1/\overline L_{\mathrm{PA}}$ satisfies
		\begin{equation}
			\frac1T\sum_{t=0}^{T-1}\mathbb E\|\mathbf g_t\|_2^2
			\leq\frac1{p_{\min}}\left(
			\frac{2\Delta_f}{\eta T}+\overline L_{\mathrm{PA}}\eta\sigma^2\right).
			\label{eq:stochastic_pa_rate}
		\end{equation}
		For $\Delta_f>0$, $\sigma>0$, and
		$T\geq2\overline L_{\mathrm{PA}}\Delta_f/\sigma^2$, the horizon-dependent
		choice $\eta=\sqrt{2\Delta_f/(\overline L_{\mathrm{PA}}\sigma^2T)}$
		gives an $\mathcal O(T^{-1/2})$ rate, provided the same admissibility
		assumption holds for that choice. More generally, for
		$0<\eta<2/\overline L_{\mathrm{PA}}$ and
		$c_\eta=\eta(1-\eta\overline L_{\mathrm{PA}}/2)>0$,
		\begin{equation}
			\frac1T\sum_{t=0}^{T-1}\mathbb E\|\mathbf g_t\|_{\mathbf P_t}^2
			\leq\frac{\Delta_f/T+\overline L_{\mathrm{PA}}\eta^2\sigma^2/2}{c_\eta}.
			\label{eq:stochastic_pa_exact_rate}
		\end{equation}
	\end{theorem}

	\begin{proof}
		Conditional unbiasedness and measurability imply
		\[
		\mathbb E_t\langle\mathbf g_t,\mathbf P_t\widetilde{\mathbf g}_t\rangle
		=\|\mathbf g_t\|_{\mathbf P_t}^2,
		\qquad
		\mathbb E_t\|\widetilde{\mathbf g}_t\|_{\mathbf P_t}^2
		\leq\|\mathbf g_t\|_{\mathbf P_t}^2+\sigma^2.
		\]
		Apply Eq.~\eqref{eq:pa_direction_descent_bound} pathwise, then condition:
		\[
		\mathbb E_t f(\mathbf W_{t+1})
		\leq f(\mathbf W_t)-c_\eta\|\mathbf g_t\|_{\mathbf P_t}^2
		+\tfrac12\overline L_{\mathrm{PA}}\eta^2\sigma^2.
		\]
		Taking total expectations and summing proves
		Eq.~\eqref{eq:stochastic_pa_exact_rate}. For
		$\eta\leq1/\overline L_{\mathrm{PA}}$, use $c_\eta\geq\eta/2$ and
		Eq.~\eqref{eq:appendix_metric_bounds} to obtain
		Eq.~\eqref{eq:stochastic_pa_rate}. The stated step size gives
		$(2/p_{\min})\sqrt{2\Delta_f\overline L_{\mathrm{PA}}\sigma^2/T}$.
		The explicit admissibility assumption is necessary: bounded variance alone
		does not bound every realized step.
	\end{proof}

	\subsection{General base-optimizer directions}
	\label{app:pa_general_directions}

	The same finite-map inequality applies to biased or adaptive directions if the
	\emph{corrected} direction remains aligned with descent.
	Keep the smoothness, lower-bound, fixed-multiplier, filtration, radius, and
	uniform true-gradient-bound assumptions above, but replace unbiasedness by the
	conditions below.

	\begin{theorem}[Conditional extension to a base direction]
		\label{thm:general_base_direction}
		Let $\mathbf d_t$ be a possibly random base direction. Suppose
		$-\eta\mathbf P_t\mathbf d_t$ is admissible almost surely and, for
		$c,C>0$ and $\sigma_d^2\geq0$,
		\begin{equation}
			\mathbb E_t\langle\mathbf g_t,\mathbf P_t\mathbf d_t\rangle
			\geq c\|\mathbf g_t\|_2^2,
			\qquad
			\mathbb E_t\|\mathbf d_t\|_{\mathbf P_t}^2
			\leq C\|\mathbf g_t\|_2^2+\sigma_d^2.
			\label{eq:pa_general_direction_conditions}
		\end{equation}
		For $\mathbf W_{t+1}=\operatorname{Retr}_{\mathbf W_t}
		(-\eta\mathbf P_t\mathbf d_t)$, every
		$0<\eta\leq c/(\overline L_{\mathrm{PA}}C)$ satisfies
		\begin{equation}
			\frac1T\sum_{t=0}^{T-1}\mathbb E\|\mathbf g_t\|_2^2
			\leq\frac{2\Delta_f}{c\eta T}
			+\frac{\overline L_{\mathrm{PA}}\eta\sigma_d^2}{c}.
			\label{eq:general_base_rate}
		\end{equation}
		For $0<\eta<2c/(\overline L_{\mathrm{PA}}C)$, the sharper form is
		\begin{equation}
			\frac1T\sum_{t=0}^{T-1}\mathbb E\|\mathbf g_t\|_2^2
			\leq\frac{\Delta_f/T+\overline L_{\mathrm{PA}}\eta^2\sigma_d^2/2}
			{\eta c-\overline L_{\mathrm{PA}}\eta^2C/2}.
			\label{eq:general_base_exact_rate}
		\end{equation}
	\end{theorem}

	\begin{proof}
		Conditioning Eq.~\eqref{eq:pa_direction_descent_bound} gives
		\[
		\mathbb E_t f(\mathbf W_{t+1})
		\leq f(\mathbf W_t)
		-(\eta c-\overline L_{\mathrm{PA}}\eta^2C/2)\|\mathbf g_t\|_2^2
		+\tfrac12\overline L_{\mathrm{PA}}\eta^2\sigma_d^2.
		\]
		Take total expectations, sum over iterations, and use $f\geq f_{\inf}$
		to obtain Eq.~\eqref{eq:general_base_exact_rate}.
		For $\eta\leq c/(\overline L_{\mathrm{PA}}C)$, its denominator is at least
		$c\eta/2$, giving Eq.~\eqref{eq:general_base_rate}.
	\end{proof}

	The alignment condition is on $\mathbf P_t\mathbf d_t$, not merely on
	$\mathbf d_t$. A descent direction before correction need not satisfy it
	afterward. These are conditional frameworks for momentum or adaptive proposals,
	not unconditional theorems for the reported AdamW/Muon runs. The bounds concern
	stationarity, not improved generalization, validation loss, or wall-clock time.

      	\section{Additional Experimental Details}
	\label{app:additional_experiments}

	\subsection{Experimental Setup}
\label{app:experimental_setup}

\noindent\textbf{Models and data.}
We evaluate PA on two LLaMA-style models and Qwen2.5-0.5B. Their main
architectural configurations are summarized in
Table~\ref{tab:model_configurations}. The two LLaMA-style models use standard
multi-head attention, whereas Qwen2.5-0.5B uses grouped-query attention with
14 query heads and 2 key/value heads. Qwen2.5-0.5B also differs substantially
in vocabulary size, native context length, and RoPE base, providing an
additional architectural setting for evaluating PA. All models are pretrained
on the C4 training split using the Hugging Face datasets library.

\begin{table*}[htbp]
    \centering
    \caption{
        Model configurations used in the pretraining experiments. Q and KV
        denote the numbers of query and key/value attention heads, respectively.
    }
    \label{tab:model_configurations}
    \small
    \setlength{\tabcolsep}{3.5pt}
    \begin{tabular}{lcccccccccc}
        \toprule
        Model
        & Layers
        & $d_{\mathrm{model}}$
        & $d_{\mathrm{ff}}$
        & Q
        & KV
        & $d_{\mathrm{head}}$
        & Vocab.
        & Max pos.
        & RoPE base
        & Params. (M) \\
        \midrule
        LLaMA-130M
        & 12
        & 768
        & 2,048
        & 12
        & 12
        & 64
        & 32,000
        & 1,024
        & $10^{4}$
        & 134.1 \\
        LLaMA-350M
        & 24
        & 1,024
        & 2,736
        & 16
        & 16
        & 64
        & 32,000
        & 1,024
        & $10^{4}$
        & 368.0 \\
        Qwen2.5-0.5B
        & 24
        & 896
        & 4,864
        & 14
        & 2
        & 64
        & 151,936
        & 32,768
        & $10^{6}$
        & 494.0 \\
        \bottomrule
    \end{tabular}
\end{table*}

\noindent\textbf{Optimizers.}
We use AdamW with $(\beta_1,\beta_2)=(0.9,0.95)$,
$\epsilon=10^{-8}$, and weight decay $0.1$. Muon uses momentum $0.95$
with Nesterov acceleration and five bfloat16 Newton--Schulz iterations, with
$\epsilon=10^{-7}$. Parameters outside the matrix groups handled by Muon use
AdamW as the fallback optimizer. For both base optimizers, PA modifies only the
RoPE-aligned query/key projection cells and leaves all remaining parameter
updates unchanged.

\noindent\textbf{Training protocol.}
All main C4 runs use sequence length 256 and a global batch size of
256 sequences, giving 65,536 tokens per optimizer update. The LLaMA-130M,
LLaMA-350M, and Qwen2.5-0.5B experiments are trained for 20,000, 60,000, and
80,000 optimizer updates using 2, 4, and 4 GPUs, respectively. These budgets
correspond to approximately 1.31B, 3.93B, and 5.24B training tokens. All runs use a $10\%$ linear warmup followed by cosine learning-rate
decay and bfloat16 training. Evaluation is performed periodically on the \mbox{C4 validation set.}

\subsection{Additional Qwen2.5-0.5B Results}
\label{app:qwen_results}

Figure~\ref{fig:qwen_pa_appendix} in
Section~\ref{sec:pretraining_convergence} reports the Qwen2.5-0.5B curves
for Muon and PA-Muon. The model and training protocol are described
in Appendix~\ref{app:experimental_setup}, the compact learning-rate check in
Appendix~\ref{app:hyperparameter_selection}, and the complete downstream
results in Section~\ref{sec:main_downstream}.

\subsection{Learning-Rate and Hyperparameter Selection}
\label{app:hyperparameter_selection}

We select learning rates and the PA correction strength using 10,000-update runs
on the 130M and 350M LLaMA-style models. All sweep runs use training and
evaluation seed 42 and the same learning-rate schedule as the main
experiments. Candidate configurations are compared using validation loss at
the final update.

\noindent\textbf{Standard PA.}
We first tune the base optimizers and the standard PA variant with
$p_i^{\mathrm{LF}}=(1+\kappa\theta_i^2)^{-1}$. For AdamW-family methods, we sweep a scalar
learning rate. For Muon-family methods, the reported learning rates are
ordered pairs $(\eta_{\mathrm{mat}},\eta_{\mathrm{fb}})$, where the query/key
projections belong to the matrix group. At 130M, we use $\kappa=35$ for PA
and sweep the learning rate. At 350M, we additionally compare
$\kappa\in\{15,35,70\}$. Table~\ref{tab:theta_hparam_sweep} summarizes the
candidate sets and the configurations selected for the long-run experiments.

\begin{table}[htbp]
    \centering
    \small
    \setlength{\tabcolsep}{4pt}
    \renewcommand{\arraystretch}{1.08}
    \caption{
        Hyperparameter selection for the base optimizers and standard PA.
        Learning rates are reported in units of $10^{-3}$. Muon-family
        learning rates are ordered pairs
        $(\eta_{\mathrm{mat}},\eta_{\mathrm{fb}})$.
        Boldface marks the selected configuration, which attains the lowest
        final validation loss among the reported candidates.
    }
    \label{tab:theta_hparam_sweep}

    \begin{tabular}{@{}llp{6.0cm}p{2.0cm}c@{}}
        \toprule
        Scale
        & Method
        & Candidate LR(s)
        & Candidate $\kappa$
        & Val. loss \\
        \midrule

        130M
        & AdamW
        & $0.6,\,0.8,\,\mathbf{1},\,1.5,\,1.8$
        & --
        & 3.4413 \\

        130M
        & PA-AdamW
        & $1,\,\mathbf{1.5},\,1.8$
        & $\mathbf{35}$
        & 3.4332 \\

        130M
        & Muon
        & $(6,1.2),\,(8,1.6),\,\mathbf{(12,2.4)},\,
           (16,3.2),\,(20,4)$
        & --
        & 3.3740 \\

        130M
        & PA-Muon
        & $(20,4),\,(24,4.8),\,\mathbf{(28,5.6)},\,
           (32,6.4)$
        & $\mathbf{35}$
        & 3.3524 \\

        \midrule

        350M
        & AdamW
        & $0.6,\,\mathbf{0.8},\,1,\,1.5,\,1.8$
        & --
        & 3.3081 \\

        350M
        & PA-AdamW
        & $0.6,\,\mathbf{0.8},\,1$
        & $15,\,35,\,\mathbf{70}$
        & 3.3013 \\

        350M
        & Muon
        & $(4,1.2),\,\mathbf{(8,2.4)},\,(10,3),\,(12,3.6)$
        & --
        & 3.2313 \\

        350M
        & PA-Muon
        & $(4,1.2),\,\mathbf{(8,2.4)},\,(10,3)$
        & $15,\,35,\,\mathbf{70}$
        & 3.2247 \\

        \bottomrule
    \end{tabular}
\end{table}

For each LLaMA model and optimizer, with or without PA, the long-run
experiment uses the configuration selected by the \mbox{corresponding sweep above.}

\noindent\textbf{Qwen2.5-0.5B.}
Because the Qwen2.5-0.5B experiments are substantially more expensive than
the LLaMA-style runs, we perform a compact learning-rate check rather than an
exhaustive sweep. For all Muon-family methods, we parameterize the learning
rate as an ordered pair
$(\eta_{\mathrm{mat}},\eta_{\mathrm{fb}})$.
Muon and PA-Muon are evaluated at
$\{(6.5,1.105),(8,1.36),(10,1.7)\}\times10^{-3}$.
We use $(8,1.36)\times10^{-3}$ as the common learning-rate pair for the
reported Qwen experiments. At this setting, the final validation losses are
$3.22636$ and $3.21921$ for Muon and PA-Muon,
respectively. This limited check is intended to identify a reasonable common
operating point rather than a fully tuned optimum for each method.

\begin{table}[htbp]
    \centering
    \small
    \caption{
        Compact learning-rate check on Qwen2.5-0.5B. Muon-family learning
        rates are ordered pairs $(\eta_{\mathrm{mat}},\eta_{\mathrm{fb}})$.
    }
    \label{tab:qwen_lr_check}
    \begin{tabular}{lcc}
        \toprule
        Method
        & Checked LR pairs ($\times10^{-3}$)
        & Val. loss \\
        \midrule
        Muon
        & $(6.5,1.105),\,\mathbf{(8,1.36)},\,(10,1.7)$
        & 3.22636 \\
        PA-Muon
        & $(6.5,1.105),\,\mathbf{(8,1.36)},\,(10,1.7)$
        & 3.21921 \\
        \bottomrule
    \end{tabular}
\end{table}

\subsection{Additional Ablation Study}
\label{app:ablations}
\label{app:ablation_strength}

Section~\ref{sec:main_ablations} reports the finite-map, sensitivity-profile,
and alignment controls. Here we give the additional correction-strength
results under the same ablation protocol.


We next examine how sensitive PA is to the strength of its angular correction.
For standard PA, we vary $\kappa$ in the low-frequency profile while keeping
the learning rate and all other settings fixed. As shown in
Table~\ref{tab:ablation_hyperparameters}, increasing $\kappa$ initially
improves the validation endpoint, after which performance remains nearly flat.
The lowest observed loss occurs at $\kappa=35$, while the results for
$\kappa\in\{35,55,75,100\}$ differ by at most $0.00036$. Thus, the benefit of
standard PA persists over a reasonably broad range of correction strengths
rather than depending on a sharply tuned value.

%
\begin{table}[htbp]
    \centering
    \caption{
        \textbf{Sensitivity to PA strength.}
        We vary the PA strength $\kappa$ while keeping the learning rate
        fixed; $0^{\dagger}$ reuses the polar-only result from
        Table~\ref{tab:ablations}. ``Gap to best'' is measured relative
        to the lowest validation loss in the table.
    }
    \label{tab:ablation_hyperparameters}

    \begingroup
    \small
    \setlength{\tabcolsep}{8pt}
    \renewcommand{\arraystretch}{1.08}

%

    \begin{tabular}{ccc}
        \toprule
        $\kappa$
        & Val. loss $\downarrow$
        & Gap to best \\
        \midrule
        $0^{\dagger}$ & 3.41352 & +0.02495 \\
        5             & 3.39528 & +0.00671 \\
        15            & 3.39271 & +0.00414 \\
        35            & \textbf{3.38857} & $0$ \\
        55            & 3.38869 & +0.00012 \\
        75            & 3.38893 & +0.00036 \\
        100           & 3.38881 & +0.00024 \\
        \bottomrule
    \end{tabular}

%
%
%
%
    \endgroup
\end{table}

\end{document}